\documentclass{article}

\usepackage[T1]{fontenc}
\usepackage{microtype}
\usepackage{graphicx}
\usepackage{booktabs}
\usepackage{array}
\usepackage{tabularx}
\usepackage{enumitem}

\PassOptionsToPackage{hyphens}{url}
\usepackage{hyperref}

\usepackage[preprint]{icml2027}
\usepackage{amsmath}
\usepackage{amssymb}
\usepackage{mathtools}
\usepackage{amsthm}

\theoremstyle{plain}
\newtheorem{theorem}{Theorem}
\newtheorem{proposition}{Proposition}

\newcommand{\carry}{\textsc{Carry}}
\newcommand{\match}{\textsc{Match}}
\newcommand{\copyop}{\textsc{Copy}}

\newcolumntype{L}{>{\raggedright\arraybackslash}X}

\icmltitlerunning{How Do Recurrent and Attention Layers Divide Labor in Hybrid Language Models?}

\begin{document}

\twocolumn[
  \icmltitle{How Do Recurrent and Attention Layers Divide Labor\\ in Hybrid Language Models?}

  \icmlsetsymbol{equal}{*}

  \begin{icmlauthorlist}
    \icmlauthor{Ke Cheng}{tencent,buaa}
    \icmlauthor{Xin Xu}{tencent,pku}
    \icmlauthor{Yixiao Chen}{thu,tencent}
    \icmlauthor{Yuan Wang}{tencent}
    \icmlauthor{Yue Liu}{tencent}
    \icmlauthor{Jun Zhang}{tencent}
    \icmlauthor{Jie Jiang}{tencent}
    \icmlauthor{Zhouchen Lin}{pku}
  \end{icmlauthorlist}

  \icmlaffiliation{tencent}{Tencent AMS, China}
  \icmlaffiliation{buaa}{State Key Laboratory of Software Development Environment, School of Computer Science and Engineering, Beihang University, Beijing, China}
  \icmlaffiliation{thu}{Department of Computer Science and Technology, Tsinghua University, Beijing, China}
  \icmlaffiliation{pku}{State Key Laboratory of General Artificial Intelligence, School of Intelligence Science and Technology, Peking University, Beijing, China}

  \icmlcorrespondingauthor{Jun Zhang}{neoxzhang@tencent.com}
  \icmlcorrespondingauthor{Zhouchen Lin}{zlin@pku.edu.cn}

  \icmlkeywords{Hybrid Language Models, Induction Circuits, Gated DeltaNet, Chunked Sparse Attention, Recurrent State Quantization, Flash Linear Attention, ICML}

  \vskip 0.26in
]

\printAffiliationsAndNotice{}

% Enforce non-runt paragraph last lines using the active two-column \columnwidth:
\setlength{\parfillskip}{0pt plus 0.68\columnwidth}

\begin{abstract}
\setlength{\parfillskip}{0pt plus 0.55\linewidth}
Hybrid language models stack linear recurrent layers with sparse global attention to reduce KV-cache memory. In associative-recall probes on controlled hybrids and \texttt{Qwen3.5}, upstream RNNs \textbf{\carry} context via local shifts and recurrent state transport to assemble target Keys, while global attention handles \textbf{\match} and \textbf{\copyop}. Removing a shared residual-stream mean reduces block-averaged Key bias and recurrent state offsets. In our five-seed Web+Python comparison, scalar decay with \textbf{\texttt{ShortConv-2 + Q-Split}} achieves the lowest distant-code perplexity. \textbf{\texttt{HybridGDN-FLA}} uses bilateral Ruiz scaling to reduce recurrent state storage from $48.0$ to $12.4\,\mathrm{MiB}$ while retaining $98.78\%$ and $98.80\%$ macro top-1 next-token agreement with uncompressed \texttt{Qwen3.5-4B} and \texttt{9B} on fixed inputs. Extending the codec to centered attention Keys and Values reduces the joint state--KV payload per $2\mathrm{K}$ tokens by $3.7{\times}\text{--}5.0{\times}$ in the tested configuration.
Code is available at \url{https://github.com/ckpassenger/hybrid-gdn-fla}.
\end{abstract}

\section{Introduction}
\label{sec:intro}

\begin{figure*}[!t]\centering
\includegraphics[width=0.95\textwidth]{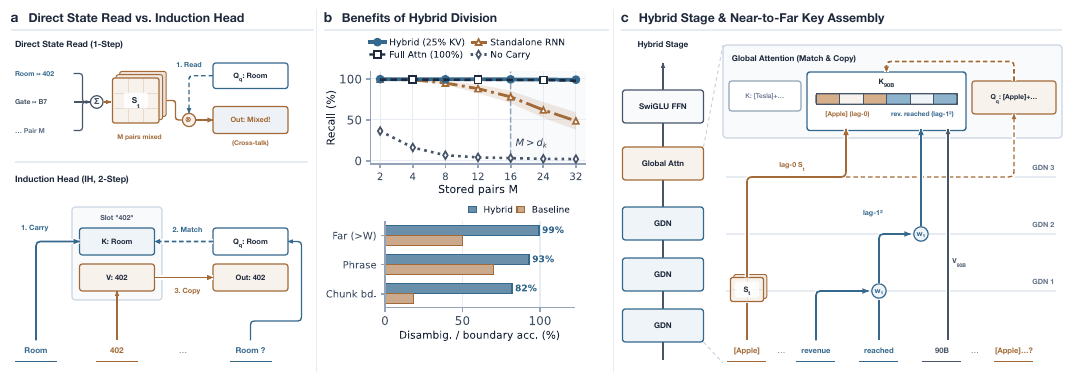}
\caption{\textbf{Direct state read vs.\ two-step induction, benefits of hybrid division, and near-to-far Key assembly.} \textbf{a}: Recalling an arbitrary in-context pair \emph{Room $\mapsto$ 402} among $M$ pairs via 1-step direct state readout mixes pairs inside $S_t$ and suffers cross-talk (top), whereas a 2-step Induction Head (\textbf{IH}) shifts \emph{Room} (\carry) into \emph{402}'s discrete Key slot so query $Q_q$ can \match\ that Key and \copyop\ \emph{402}'s Value (bottom). \textbf{b}: The tested hybrid retains recall past $M{>}d_k$ with $25\%$ of the full-attention KV memory (top) and handles window walls, phrase crowding, and chunk-boundary splits in the reported probes (bottom). \textbf{c}: Stacked GDN layers splice local phrases (\texttt{lag-1}) and carry distant cues (\texttt{[Apple]}, \texttt{lag-0} $S_t$) into $K_{\text{90B}}$ for global attention.}
\label{fig:intro}
\end{figure*}

Linear recurrent neural networks (RNNs) compress arbitrarily long histories into a fixed-size state matrix, offering constant memory per layer at the cost of linear cross-talk as stored items accumulate~\citep{gu2024mamba,yang2024gla,jelassi2024copying}. Standard Transformers instead allocate a dedicated key--value (KV) slot to every past token, enabling exact lookup while growing KV memory linearly with sequence length. Recent frontier models---such as \texttt{Qwen3.5/3.8}~\citep{qwen35model,qwen35_9b_model,qwen2026design}, \texttt{Kimi Linear/K3}~\citep{kimi2025linear,kimi2026k3}, \texttt{MiniMax-01}~\citep{li2025minimax}, and \texttt{OLMo Hybrid}~\citep{merrill2026olmohybrid}---combine both designs at varying ratios, using linear RNN blocks such as Gated DeltaNet (GDN)~\citep{schlag2021linear,yang2025gdn} or KDA~\citep{kimi2025linear} alongside global attention~\citep{lieber2024jamba,ren2025samba,blakeman2025nemotron}. With equal KV size per attention layer, a $3{:}1$ hybrid uses one quarter of the global KV memory of a same-depth full-attention model. Hybrid performance on long documents and repository-scale code depends on the architecture and task~\citep{arora2024zoology,arora2025mechanistic,wang2025hybrid,cooper2026expressivity}. Because grammatical fluency and static world facts can be stored in model weights, the critical test of long-context memory is \emph{in-context associative recall}: retrieving an arbitrary variable or pairing introduced hundreds of tokens earlier in the current prompt. Rather than searching layer ratios, we ask via associative recall: \emph{how do recurrent and attention layers divide labor?}

Consider a prompt that assigns temporary pairs on the fly---such as \emph{Room 402} and \emph{Gate B7}---and later queries \emph{Room} to recover \emph{402}, a dynamic binding absent from pretraining weights. Under attention's lookup rule, each historical token slot stores two vectors: a search tag (\textbf{Key}) compared against future queries, and a content vector (\textbf{Value}) returned upon a match. If every slot only labels itself, querying history with \emph{Room} matches the earlier \emph{Room} slot (returning \emph{Room}), while the slot holding \emph{402} is not labeled \emph{Room} and goes missed. A direct read from a linear RNN can superimpose these associations into $S_t = \sum_{i=1}^M k_i v_i^\top \in \mathbb{R}^{d_k\times d_v}$, introducing cross-talk~\citep{jelassi2024copying,bick2025gather}. In the Gaussian approximation used for Fig.~\ref{fig:intro}b, the $V{-}1$ distractor scores are independent standard normals, independent of a standard normal target score shifted by $\sqrt{d_k/(M-1)}$ for $M\ge 2$. The probability of selecting the target is
\begin{equation}
  P_{\mathrm{RNN}}(M; d_k,V) = \mathbb{E}_{z\sim\mathcal{N}(0,1)}\!\left[\Phi\!\left(\sqrt{\tfrac{d_k}{M-1}} + z\right)^{V-1}\right].
  \label{eq:ceiling}
\end{equation}
Transformers instead solve this mismatch via a two-layer \textbf{Induction Head (IH)}~\citep{elhage2021framework,olsson2022induction,singh2024induction}: an upstream layer shifts \emph{Room} one step forward (\textbf{\carry}) into \emph{402}'s \textbf{Key}~\citep{cheng2026interface} while keeping \emph{402} in its \textbf{Value}, so a later head can \textbf{\match} that Key and \textbf{\copyop} \emph{402} (Fig.~\ref{fig:intro}a, bottom).

Building on the source-key interface identified by \citet{cheng2026interface}, we use \carry, \match, and \copyop\ to trace recall in controlled hybrids and \texttt{Qwen3.5-4B}/\texttt{9B}. Upstream contiguous RNN layers take over \textbf{\carry}: instead of reading answers from their own state, they shift predecessor features one step forward into the target Key, chaining shifts across adjacent RNN layers when nearby candidates share an immediate token (\texttt{user.score = 95} vs.\ \texttt{team.score = 80}). Downstream sparse global attention leaves shifting to the RNNs to focus on \textbf{\match} and \textbf{\copyop} (Fig.~\ref{fig:intro}b,c).

If upstream RNNs shift nearby words to form local phrases, is their recurrent state matrix redundant---could stateless sliding-window attention (SWA) replace it? In long documents, identical local phrases often recur under different distant headers (\emph{revenue reached 90B} under \texttt{[Report: Apple]} vs.\ \emph{revenue reached 25B} under \texttt{[Report: Tesla]}), placing the disambiguating header hundreds of tokens outside any local window. In the tested distant-twin prompts, stateless windows drop to chance and stateful hybrids retain high accuracy (Fig.~\ref{fig:intro}b, bottom). Here the RNN's persistent recurrent state picks up where local shifts end, carrying distant section context across paragraphs to merge with local phrases inside the target Key (Fig.~\ref{fig:intro}c).

\begin{figure*}[!t]\centering
\includegraphics[width=0.95\textwidth]{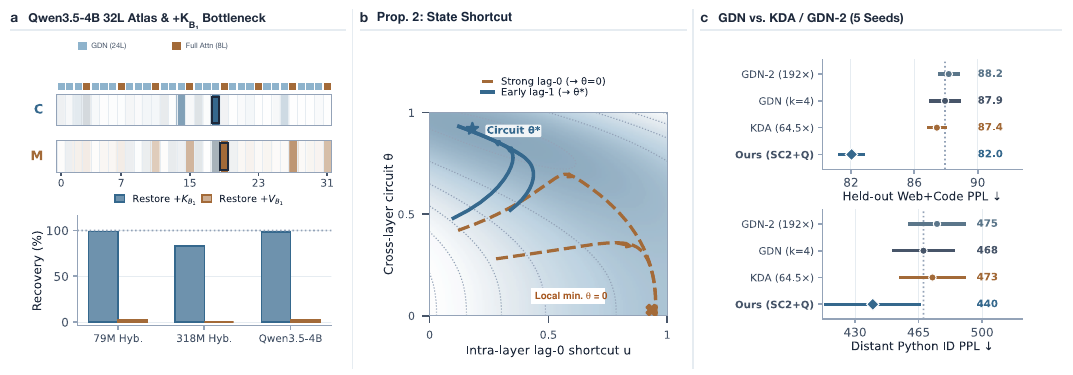}
\caption{\textbf{Causal division of labor, reduced shortcut dynamics, and fixed-corpus gating comparison.} \textbf{a}: Counterfactual \carry\ (\textbf{C}) and \match\ (\textbf{M}) across \texttt{Qwen3.5-4B} (top), with single-tensor restoration of the clean target Key $K_{B_1}$ (bottom). \textbf{b}: Example trajectories near the unformed local minimum and toward a nonzero cross-layer solution (Proposition~\ref{prop:saddle}). \textbf{c}: Fixed-corpus Web+Python and distant-code perplexity across \texttt{GDN}, \texttt{KDA}, \texttt{GDN-2}, and \texttt{ShortConv-2 + Q-Split}.}
\label{fig:interface}
\end{figure*}

Keeping the recurrent state open via slow scalar decay raises a question: what else accumulates inside that state? \texttt{RMSNorm} rescales activations without subtracting their mean, and asymmetric \texttt{SiLU} and \texttt{SwiGLU} updates can contribute to a shared token mean $\mu_h$ in the residual stream. Removing $\mu_h$ reduces both the similarity of block-averaged routing Keys in Chunked Sparse Attention (\texttt{CSA}) and recurrent state offsets (\S\ref{sec:sparse}). Under matched pretraining, channel-wise gates allow individual channels to retain information longer, which could favor early direct reads from recurrent state. Scalar decay with decoupled query shifts (\textbf{\texttt{ShortConv-2 + Q-Split}}) achieves the lowest distant-code perplexity in our five-seed comparison (\S\ref{sec:training}). At inference, the leading modes in scalar-gated \texttt{Qwen3.5} states align across inputs. Truncating the lower-energy modes impairs the multi-hop probes. Motivated by these observations, we scale recurrent states with bilateral Ruiz and apply the same scaling to causally centered attention Keys and Values (\S\ref{sec:biopsy}--\S\ref{sec:compression}). Our contributions are:
\begin{enumerate}[leftmargin=*,nosep,topsep=1.5pt,itemsep=1pt]
\item \textbf{Near-to-far Key assembly and residual mean (\S\ref{sec:division}):} We identify the target Key as the main interface in restoration probes, trace multi-layer \texttt{lag-1} shifts and \texttt{lag-0} transport beyond the SWA receptive field, and test how removing $\mu_h$ affects both \texttt{CSA} routing Keys and GDN states.
\item \textbf{Training competition and gate design (\S\ref{sec:training}):} We derive a state-shortcut threshold in a reduced objective (Proposition~\ref{prop:saddle}) and compare channel gates with scalar-gated \textbf{\texttt{ShortConv-2 + Q-Split}} in five-seed Web+Python pretraining.
\item \textbf{State anatomy and unified Ruiz compression (\S\ref{sec:biopsy}--\S\ref{sec:discussion}):} We probe the leading and low-energy state modes, bound normalized rounding and recurrent error under the assumptions of Theorems~\ref{thm:single} and~\ref{thm:multi}, and reduce the joint state--KV payload per $2\mathrm{K}$ tokens by $3.7{\times}\text{--}5.0{\times}$ on \texttt{4B}/\texttt{9B}.
\end{enumerate}

\section{Division of Labor: Near-to-Far Key Relay}
\label{sec:division}

\subsection{Hybrid Preliminaries and Causal Localization}
\label{sec:prelim}
\label{sec:probes}
Modern hybrids such as \texttt{Qwen3.5-4B} and \texttt{9B}~\citep{qwen35model,qwen35_9b_model} repeat stages of three contiguous GDN blocks followed by one global attention block (Appendix~\ref{app:setup}). In each GDN block~\citep{yang2025gdn}, \texttt{RMSNorm}-scaled hidden states $h_t\in\mathbb{R}^d$ project into $u_t^{(q)}, u_t^{(k)}\in\mathbb{R}^{H_k d_k}$ and $u_t^{(v)}\in\mathbb{R}^{H_v d_v}$ before passing through a short causal convolution (\texttt{ShortConv-}$k$) and \texttt{SiLU}:
\begin{equation}
  \tilde{u}_t = \operatorname{SiLU}\!\Big(\underbrace{w_0^{(u)}\odot u_t}_{\text{\texttt{lag-0}}} + \underbrace{w_1^{(u)}\odot u_{t-1}}_{\text{\texttt{lag-1}}} + \!\sum_{\tau=2}^{k-1}\! w_\tau^{(u)}\odot u_{t-\tau}\Big).
  \label{eq:shortconv}
\end{equation}
Here tap $w_0^{(u)}$ (\texttt{lag-0}) passes token $t$'s unshifted features into the recurrence, whereas tap $w_1^{(u)}$ (\texttt{lag-1}) shifts predecessor $t{-}1$ into step $t$. With $\ell_2$-normalized $\hat{k}_t{=}\tilde{k}_t/\|\tilde{k}_t\|_2$ and $\hat{q}_t{=}\tilde{q}_t/(\sqrt{d_k}\|\tilde{q}_t\|_2)$, recurrent state $S_t\in\mathbb{R}^{d_k\times d_v}$ updates via the gated delta rule
\begin{equation}
  S_t = \alpha_t(I - \beta_t \hat{k}_t \hat{k}_t^\top) S_{t-1} + \beta_t \hat{k}_t v_t^\top,\quad
  o_t = g_t \odot (S_t^\top \hat{q}_t),
  \label{eq:gdn_rule}
\end{equation}
controlled by scalar decay and write gates $\alpha_t,\beta_t\in(0,1)$.

\begin{figure*}[!t]\centering
\includegraphics[width=0.95\textwidth]{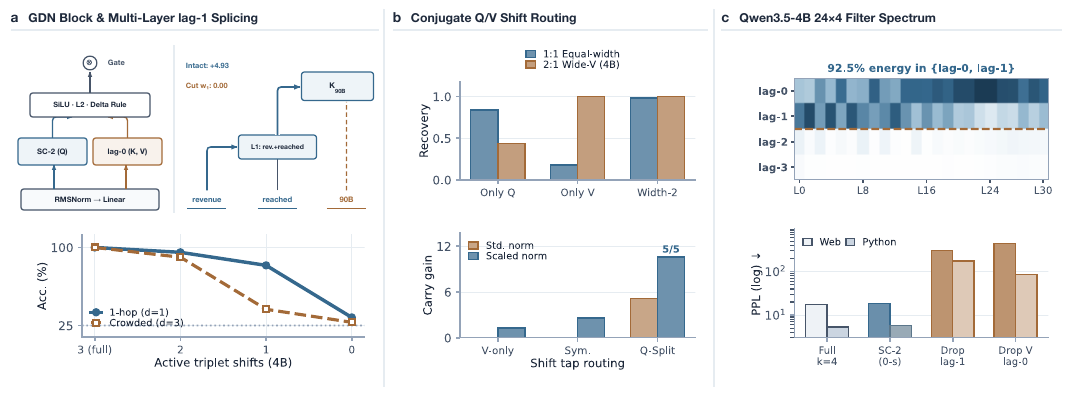}
\caption{\textbf{Near-context phrase assembly: \texttt{Q-Split} block, multi-layer \texttt{lag-1} splicing, and \texttt{ShortConv-2} collapse.} \textbf{a}: \texttt{Q-Split} schematic and two-step splicing across \emph{revenue reached 90B} where cutting the second layer's $w_1$ tap halts rescue (top), plus shift-budget degradation in \texttt{Qwen3.5-4B} (bottom). \textbf{b}: Conjugate shift routing across head-width ratios (top) and multi-seed \carry\ gain under \texttt{Q-Split} (bottom). \textbf{c}: Layerwise $4{\times}24$ \texttt{ShortConv} collapse onto $\{\texttt{lag-0},\texttt{lag-1}\}$ in \texttt{Qwen3.5-4B} (top) and tap-pruning perplexity (bottom).}
\label{fig:lag1}
\end{figure*}

From Eqs.~\eqref{eq:shortconv}--\eqref{eq:gdn_rule}, each GDN layer has both a local shift ($w_1$) and a recurrent state ($S_t$), so it could either prepare Keys for attention or answer queries from $S_t$. In paired prompts $A\,B_1\ldots C\,D_1\ldots A_q$ ($A\,B_1$ like \emph{Room 402}, distractor $C\,D_1$ like \emph{Gate B7}, query $A_q$), we patch RMS-matched counterfactual residual updates $u_\ell(p){=}h_\ell(p){-}h_{\ell-1}(p)$ at target slot $p{=}B_1$ (\carry) or query $p{=}q$ (\match; Appendix~\ref{app:probes})~\citep{geiger2023causal,zhang2024patching,jiang2026circuit,cheng2026interface}. In controlled hybrids, the 79M/318M models, and \texttt{Qwen3.5-4B}, the strongest \carry\ effects occur in upstream GDN layers and the strongest \match\ effects occur in global attention (Fig.~\ref{fig:interface}a). After upstream corruption, restoring the projected target Key $K_{B_1}$ recovers nearly the full clean target-over-distractor logit gap. Restoring $V_{B_1}$ or $Q_q$ has little effect in this intervention. The target Key is the main inter-module interface identified by these probes.

\subsection{Near-to-Far Disambiguation Relay}
\label{sec:two_arms}
\label{sec:lag1}
When a prompt assigns a unique pair like \emph{Room 402}, shifting \emph{Room} one step into \emph{402}'s Key suffices. Real code and documents, however, repeat words at both local and cross-section distances, requiring upstream GDN layers to combine \texttt{lag-1} shifts with unshifted \texttt{lag-0} state transport:

\textbf{Near-context phrases via stacked \texttt{lag-1} shifts.} When candidates share an immediate predecessor (\texttt{user.score = 95} vs.\ \texttt{team.score = 80}), a single one-step shift places only \texttt{=} into both target Keys. Tracing multi-word spans such as \emph{revenue reached 90B} across consecutive GDN layers shows that hybrids resolve near collisions by chaining one-step shifts across depth ($\texttt{lag-2}{=}\texttt{lag-1}\circ\texttt{lag-1}$; Fig.~\ref{fig:lag1}a, top): the first GDN shifts \emph{revenue} into \emph{reached}, and the next shifts that composite phrase into $K_{\text{90B}}$, losing all rescue once the second layer's $w_1$ tap is cut. This depthwise chaining explains why contiguous RNN stages beat alternating layer-by-layer stacks at half the KV budget (Appendix Table~\ref{tab:app_lag1}) and why pruning intra-stage shifts in \texttt{Qwen3.5-4B} steadily degrades crowded disambiguation (Fig.~\ref{fig:lag1}a, bottom). Within each GDN block, heads with equal query and value width route shifts through queries so limited value channels preserve unshifted \texttt{lag-0} identity, whereas double-width value heads in \texttt{Qwen3.5-4B} split abundant value channels between \texttt{lag-0} and \texttt{lag-1} (Fig.~\ref{fig:lag1}b, top; Appendix~\ref{app:ablations}). Because depthwise chaining already covers multi-token phrases while wider filters dilute early gradient signal~\citep{liu2026mechanics}, trailing taps $\{\texttt{lag-2},\texttt{lag-3}\}$ decay toward zero across all 24 GDN layers of \texttt{Qwen3.5-4B}: zero-shot pruning to \textbf{\texttt{ShortConv-2}} preserves Web and Python perplexity, whereas dropping \texttt{lag-1} causes collapse (Fig.~\ref{fig:lag1}c; Table~\ref{tab:lag1_summary}).

\begin{figure*}[!t]\centering
\includegraphics[width=0.95\textwidth]{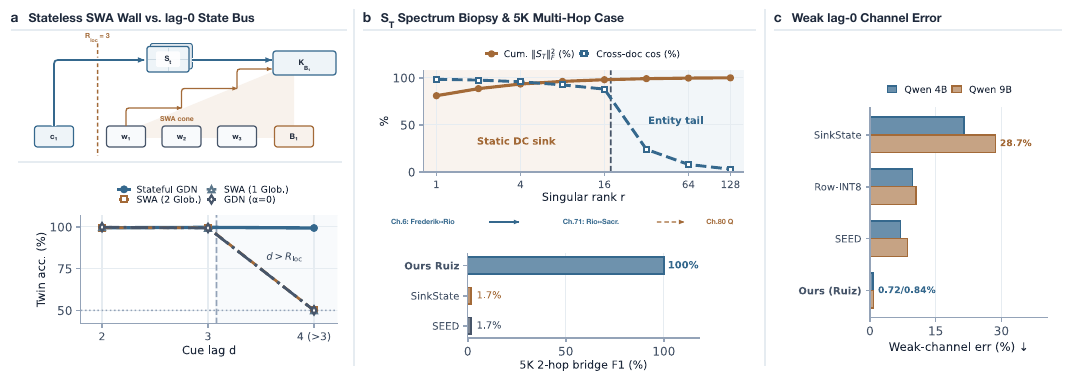}
\caption{\textbf{Stateless SWA horizon wall, $S_T$ singular-spectrum anatomy, and weak-channel error.} \textbf{a}: Receptive-cone schematic (top) and twin-disambiguation curves (bottom) showing chance-level results beyond $R_{\mathrm{local}}{=}L(W{-}1)$ for the tested windowed variants and higher accuracy for stateful GDN. \textbf{b}: Cumulative Frobenius energy vs.\ cross-document subspace cosine across singular rank $r$---separating the constant DC sink from passage entity tails (top)---plus multi-hop survival on \texttt{MuSiQue} (bottom). \textbf{c}: Dual-scale weak-channel error.}
\label{fig:lag0}
\end{figure*}

\textbf{Distant cross-section cues via \texttt{lag-0} state transport.} If two-tap shifts already assemble local phrases, could stateless sliding-window attention (SWA, as in \texttt{Gemma 2/3}~\citep{team2024gemma2,team2025gemma3}) replace recurrent state $S_t$? When \emph{revenue reached 90B} under \texttt{[Report: Apple]} and \emph{revenue reached 25B} under \texttt{[Report: Tesla]} share the exact local phrase while headers sit hundreds of tokens earlier, stateless windows hit a strict horizon:
\begin{proposition}[Stateless pre-read horizon ceiling]
\label{prop:horizon}
If $K_{B_1}$ is built by $L$ stateless causal layers of window $W$, it is invariant to tokens more than $L(W{-}1)$ steps before $B_1$. For twin disambiguation at cue lag $d>L(W{-}1)$, paired accuracy is at most $50\%$ when the downstream reader receives only the invariant candidate and query representations (Appendix~\ref{app:proof_horizon}).
\end{proposition}
In the tested twin prompts, once the section header moves past $R_{\mathrm{local}}$, single- and multi-stage SWA hybrids drop to $50\%$ chance, whereas stateful GDN sustains high accuracy by carrying the distant cue via $\alpha_t S_{t-1}$ (\texttt{lag-0}) into $K_{B_1}$---and reverts to chance if $\alpha_t{=}0$ (Fig.~\ref{fig:lag0}a). Local \texttt{lag-1} shifts and persistent \texttt{lag-0} state transport thus handle the near and far ranges of Key assembly together.

\subsection{Downstream Receivers and Shared $\mu_h$ Sink}
\label{sec:sparse}
Continuous upstream GDN layers assemble target Keys before downstream global attention. Chunked Sparse Attention (\texttt{CSA}~\citep{yuan2025nsa,zhu2026periodic}) pools Keys within fixed-size blocks to form summary Keys for routing. In the reported probes, this pooling has a boundary blind spot when a cue ends Block~$b$ and its target starts Block~$b{+}1$. Upstream GDN shifts and $\mu_h$-centered routing improve recall at the boundary. We also evaluate post-binding KV sharing and global attention without rotary embeddings (Global NoPE; Appendix~\ref{app:csa_details}, Fig.~\ref{fig:sparse}, Table~\ref{tab:app_sparse}).

Summary Keys from unrelated blocks show high cosine similarity (\textbf{\texttt{CSA} sink}~\citep{zhu2026periodic}). Unlike \texttt{LayerNorm}, which subtracts the per-token channel mean, \texttt{RMSNorm} rescales without centering. The residual stream $h_\ell=h_{\ell-1}+\Delta_\ell$ can therefore retain a nonzero mean $\mu_h$ across tokens. Asymmetric \texttt{SiLU} and \texttt{SwiGLU} updates can contribute to that mean.

Attention and GDN layers both read the residual stream $h_\ell$. Averaging over a \texttt{CSA} block preserves the contribution of $\mu_h$ to its summary Key while reducing token-specific fluctuations. Slow scalar decay in GDN can also retain offsets in $S_t$. In the reported interventions, subtracting $\mu_h$ reduces both the block Key bias and recurrent state offsets (Appendix Fig.~\ref{fig:sparse}a, Table~\ref{tab:app_sparse}, and \S\ref{sec:biopsy}).

\section{Training Harmony: Preventing Shortcuts}
\label{sec:training}

\subsection{Cooperation at Inference vs.\ Early Competition}
\label{sec:saddle}
If upstream RNNs and downstream attention divide recall so cleanly at inference, why does changing only the RNN gate during pretraining---under the \emph{exact same fixed corpus and batch order}---alter distant code modeling so sharply? Early optimization pits two pathways of very different speeds against each other.

Forming the cross-layer \carry--\match--\copyop\ circuit multiplies three parameter stages $\theta_1\theta_2\theta_3$ (\texttt{lag-1} shift $\to$ target Key projection $\to$ query readout), which has tiny gradients near random initialization. Reading directly from the RNN's intra-layer state $u$ (\texttt{lag-0} direct read) instead uses a linear path that can reduce loss quickly on short early-training spans~\citep{shen2026competing}, motivating the reduced objective below.
\begin{proposition}[State shortcut and shift threshold]
\label{prop:saddle}
In $\mathcal{J}(u,\theta) = \tfrac{1}{2}(y - u - \theta_1\theta_2\theta_3)^2 + \tfrac{\mu}{2}u^2 + \tfrac{\lambda}{2}\sum_{i=1}^3\theta_i^2$ with $y,\mu,\lambda>0$, the state optimum $u^*(\theta){=}(y-\theta_1\theta_2\theta_3)/(1+\mu)$ attenuates the residual driving $\theta$ by $\mu/(1+\mu)$. The reduced objective has a strict local minimum at $\theta=0$. With $\theta_1$ fixed at $\Theta_1$, the Hessian in $(\theta_2,\theta_3)$ at $(0,0)$ has negative curvature exactly when $|\Theta_1| > \lambda(1+\mu)/(\mu y)$. This threshold diverges as $\mu\downarrow 0$ (Appendix~\ref{app:proof_saddle}).
\end{proposition}

\begin{figure*}[!t]\centering
\includegraphics[width=0.95\textwidth]{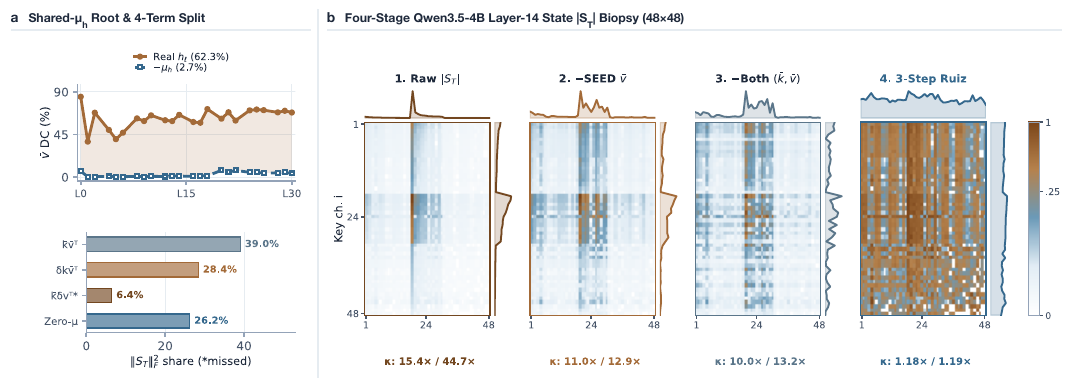}
\caption{\textbf{Residual-mean subtraction and four-stage state $|S_T|$ analysis in \texttt{Qwen3.5-4B}.} \textbf{a}: Subtracting residual mean $\mu_h$ reduces $\bar{v}$ DC offset energy across the 24 GDN layers (top). The four-term decomposition shows the horizontal $\bar{k}\delta v^\top$ band remaining after unilateral $\bar{v}$ removal (bottom). \textbf{b}: Layer-14 $|S_T|$ shows the first-moment cross, the residual band after $\bar{v}$ removal, the variance cross after removing both means, and the result of bilateral Ruiz scaling.}
\label{fig:cross_biopsy}
\end{figure*}

When predecessor shifts and state writes use shared parameters, opposing gradients ($g_{\mathrm{shift}}^\top g_{\mathrm{state}}{<}0$) can reduce the improvement in the \carry\ loss. For a step of size $\eta$ along their weighted sum, the first-order change is
\begin{equation}
  \Delta\mathcal{L}_{\mathrm{carry}} = -\eta\big(\pi_1\|g_{\mathrm{shift}}\|^2 + \pi_0\, g_{\mathrm{shift}}^\top g_{\mathrm{state}}\big) + \mathcal{O}(\eta^2).
  \label{eq:shared_grad}
\end{equation}

\subsection{Channel Gates vs.\ Decoupled Scalar Shifts}
\label{sec:disc_gates}
Channel-wise gates address a different design goal by allowing each state channel to decay independently. Compared with scalar \texttt{GDN}, \texttt{KDA}~\citep{kimi2025linear} and \texttt{GDN-2}~\citep{hatamizadeh2026gdn2} increase the recurrent gate parameter count by $64{\times}\text{--}192{\times}$ in the stated geometry (Appendix~\ref{app:gate_params}). Symmetric erasure addresses the non-normal erase instability in \texttt{GDN-2}~\citep{zhang2026stablegdn2}. In the matched Web+Python runs, \texttt{KDA} has mean overall perplexity $87.4$ compared with $87.9$ for \texttt{GDN} (Table~\ref{tab:recall_split}, Fig.~\ref{fig:interface}c).

\begin{table}[!t]\centering\footnotesize\setlength{\tabcolsep}{0pt}
\caption{\textbf{Fixed-corpus multi-seed Web+Python hybrid pretraining: gate ratio (at \texttt{9B}), perplexity ($\downarrow$), and row/column skew ($\downarrow$).}}
\label{tab:recall_split}
\begin{tabular*}{\linewidth}{@{\extracolsep{\fill}}lrrrrr@{}}\toprule
Mixer & Gate$\times$ & Total & Ambig. & Code & $\kappa_r,\kappa_c$\\\midrule
\texttt{GDN} ($k{=}4$) & $1.0{\times}$ & $87.9{\pm}0.9$ & $16.4$ & $467.7$ & $(3.97, 2.64)$\\
\texttt{KDA} ($k{=}4$) & $64.5{\times}$ & $87.4{\pm}0.5$ & $16.2$ & $472.6$ & $(5.11, 2.70)$\\
\texttt{GDN-2} ($k{=}4$) & $192{\times}$ & $88.2{\pm}0.6$ & $16.2$ & $475.1$ & $(4.74, 3.45)$\\
\textbf{\texttt{GDN (SC-2+Q)}} & $\mathbf{1.0{\times}}$ & $\mathbf{82.0{\pm}0.7}$ & $\mathbf{15.3}$ & $\mathbf{439.8}$ & $(4.23, \mathbf{2.44})$\\
\bottomrule
\end{tabular*}
\end{table}

In hybrids, channels near unit retention ($\alpha_i{\to}1$) could favor early direct reads from state, as modeled in Proposition~\ref{prop:saddle}. Both channel-gated variants have higher mean distant Python-identifier perplexity ($472.6$ and $475.1$ versus $467.7$) and higher mean row and column skew than \texttt{GDN}. Each has higher distant-code perplexity in three of five paired seeds. \textbf{\texttt{ShortConv-2 + Q-Split}} keeps scalar decay and isolates a two-tap shift on half the query heads, with keys and values kept at \texttt{lag-0}. It achieves the lowest overall, ambiguous-repeat, and distant-code perplexity on all five seeds without adding gate parameters (Table~\ref{tab:recall_split}, Figs.~\ref{fig:interface}c and \ref{fig:lag1}b).

\section{State Anatomy: DC Sink vs.\ Entity Tail}
\label{sec:biopsy}
\label{sec:lag0}

\subsection{Dominant Background Modes vs.\ Weak Entity Tail}
\label{sec:weak_mem}
The horizon probes in \S\ref{sec:two_arms} show the value of keeping recurrent state across chunks. On the tested \texttt{MuSiQue} inputs, the leading singular modes hold most of $S_T$s Frobenius energy. This concentration motivates low-rank SVD codecs such as \texttt{SinkState}~\citep{jiang2026sinkstate} and \texttt{SEED}~\citep{ma2026seed}. We test how truncating lower-energy modes affects multi-hop retrieval.

The dominant singular modes ($r{\le}16$) align closely across the sampled medical, Python, and historical documents (Fig.~\ref{fig:lag0}b, top). This alignment is consistent with a shared static component. Truncating lower-energy modes degrades performance on probes involving multi-hop bridges such as \emph{Frederik $\mapsto$ Rio Linda $\mapsto$ Sacramento}. Bilateral equilibration retains the full matrix shape and yields lower weak-channel reconstruction error and higher token agreement on the reported multi-document inputs at both scales (Fig.~\ref{fig:lag0}b,c, Appendix Table~\ref{tab:lag0_cross}).

\begin{figure*}[!t]\centering
\includegraphics[width=0.95\textwidth]{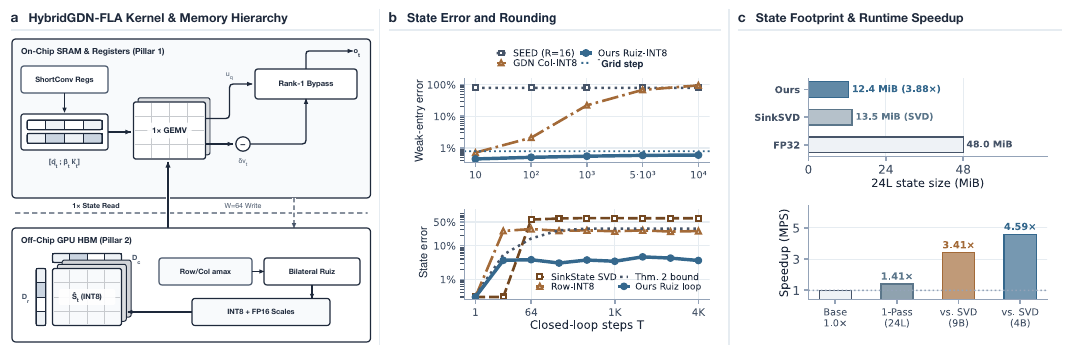}
\caption{\textbf{\texttt{HybridGDN-FLA} dataflow, quantization error, and runtime.} \textbf{a} An on-chip single-pass update and off-chip \texttt{INT8} state storage with prescaled \texttt{FP16} factors $D_r,D_c$. \textbf{b} Observed single-step weak-entry error over the tested skew range (top) and recurrent rollout error under shared inputs (bottom). Theorems~\ref{thm:single} and~\ref{thm:multi} bound normalized rounding error and state-error propagation, respectively. \textbf{c} State memory footprint (top) and measured speedups over SVD codecs (bottom).}
\label{fig:bounds}
\end{figure*}

\subsection{Why Direct Quantization Fails: Scale Skew}
\label{sec:cross}
If full rank must be kept, why does direct per-row quantization still fail? Streaming interventions across all 32 layers of \texttt{Qwen3.5-4B} and Layer-14 $|S_T|$ maps reveal two cross-shaped biases (\texttt{+}) that widen step sizes and round weak tail entities to zero (Fig.~\ref{fig:cross_biopsy}):
\begin{enumerate}[leftmargin=*,nosep,topsep=1.5pt,itemsep=1.5pt]
\item \textbf{First-moment $(\bar{k},\bar{v})$ cross and shared residual mean.} Because \texttt{RMSNorm} rescales without centering, the stream $h_\ell$ can retain a nonzero token mean $\mu_h$. The intervention $h_\ell\mapsto h_\ell-\mu_h$ reduces both the \texttt{CSA} block bias~\citep{zhu2026periodic} and the GDN $\bar{v}$ sink across depth (Figs.~\ref{fig:sparse}a and \ref{fig:cross_biopsy}a). In $|S_T|$, $(\bar{k},\bar{v})$ forms a cross whose horizontal $\bar{k}\delta v^\top$ arm survives unilateral $\bar{v}$ subtraction in \texttt{SEED}.
\item \textbf{Second-moment $(\sigma_k,\sigma_v)$ variance cross.} Heterogeneous channel variances leave a pronounced cross after subtracting both means (Fig.~\ref{fig:cross_biopsy}b-3). Bilateral Ruiz scaling $D_r^{-1}S_TD_c^{-1}$ balances row and column maxima before integer quantization (Fig.~\ref{fig:cross_biopsy}b-4).
\end{enumerate}

\section{Recurrent State Compression with \texttt{HybridGDN-FLA}}
\label{sec:compression}
\label{sec:operator}

\subsection{Bilateral Ruiz Codec and Single-Pass Kernel}
\label{sec:twopillar}
We build \textbf{\texttt{HybridGDN-FLA}} as \texttt{FLA}-compatible kernels~\citep{yang2024fla} that pair Ruiz matrix scaling~\citep{ruiz2001scaling} with a single-pass update (Fig.~\ref{fig:bounds}a; Appendix~\ref{app:algo}).

\textbf{Prescaled-\texttt{FP16} bilateral Ruiz \texttt{INT8} state codec.} At each $W$-token boundary, we factor out the head peak $s_{\max}=\max_{i,j}|S_{t,ij}|$ and apply alternating column and row $\ell_\infty$ Ruiz updates. Each divides columns or rows by the square root of their peak magnitude. The reference implementation uses four iterations and a final column normalization. It stores prescaled \texttt{FP16} factors $D_r,D_c$ and quantizes the scaled entries of $S_t=s_{\max}D_r\widehat{S}_tD_c$ on a symmetric \texttt{INT8} grid (Appendix~\ref{app:algo}). It uses \texttt{amax}, \texttt{sqrt}, and division without calibration data, least squares, or SVD. Related weight scaling methods include \texttt{SINQ}~\citep{muller2025sinq}, \texttt{KVarN}~\citep{muller2026kvarn}, and \texttt{LeapQuant}~\citep{pan2026leapquant}. Appendix~\ref{app:stepquant_rollout} compares the 6-bit rollout with \texttt{STEPQuant}~\citep{yao2026stepquant}.

\textbf{Register-folded single-pass recurrent step.} Our kernel keeps causal taps in on-chip registers and combines the two state products in one stacked read $[\hat{q}_t,\,\beta_t\hat{k}_t]^\top(\alpha_t S_{t-1})$ plus a rank-one correction $(\hat{q}_t^\top\hat{k}_t)\delta v_t$. This replaces two reads of the recurrent state with one relative to the two-pass update. Appendix~\ref{app:algo} gives the extensions to \texttt{KDA} and \texttt{GDN-2}.

\begin{figure*}[!t]\centering
\includegraphics[width=0.95\textwidth]{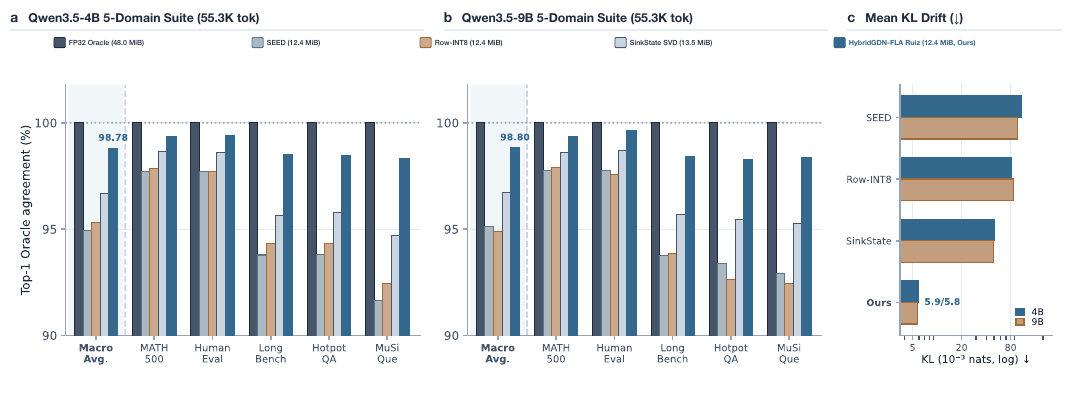}
\caption{\textbf{Online chunk-boundary ($W{=}64$) state compression across five domains on \texttt{Qwen3.5-4B} and \texttt{9B}.} \textbf{a,b}: Fixed-input next-token top-1 agreement with the uncompressed \texttt{FP32 Oracle} across math, code, long-document QA, and multi-hop retrieval. \textbf{c}: Five-domain mean output KL divergence relative to the oracle.}
\label{fig:bench}
\end{figure*}

\begin{table*}[!t]\centering\footnotesize\setlength{\tabcolsep}{0pt}
\caption{\textbf{Online chunk-boundary ($W{=}64$) state compression across five domains ($110{,}592$ fixed-input token positions) on \texttt{Qwen3.5-4B} and \texttt{9B}.} Footprint ($\mathrm{MiB}$), runtime ($\mathrm{s}\downarrow$), Top-1 agreement (\%) with \texttt{FP32 Oracle} ($\uparrow$), and mean KL drift ($10^{-3}$ nats $\downarrow$).}
\label{tab:dual_scale}
\begin{tabular*}{\textwidth}{@{\extracolsep{\fill}}lrrrrrrrrr@{}}\toprule
Scale \& Online State Codec ($W{=}64$) & MiB & Time $\downarrow$ & \textbf{Macro $\uparrow$} & MATH-500 & HumanEval & LongBench & HotpotQA & MuSiQue & \textbf{KL $\downarrow$}\\\midrule
\multicolumn{10}{@{}l}{\textit{\texttt{Qwen3.5-4B} ($24$ GDN layers, $55{,}296$ evaluated token positions across five long-context domains)}}\\
\emph{Dense \texttt{FP32} Oracle} & $48.0$ & --- & \emph{100.00\%} & \emph{100.00\%} & \emph{100.00\%} & \emph{100.00\%} & \emph{100.00\%} & \emph{100.00\%} & \emph{0.00}\\
Naive 1D \texttt{Row-INT8} & $12.4$ & $\mathbf{136\mathrm{s}}$ & $95.32\%$ & $97.84\%$ & $97.69\%$ & $94.31\%$ & $94.33\%$ & $92.44\%$ & $80.64$\\
\texttt{SEED} $\bar{v}$ + SVD ($R{=}16$) & $12.4$ & $792\mathrm{s}$ & $94.92\%$ & $97.73\%$ & $97.70\%$ & $93.78\%$ & $93.79\%$ & $91.62\%$ & $108.82$\\
\texttt{SinkState} SVD ($R{=}18$) & $13.5$ & $787\mathrm{s}$ & $96.67\%$ & $98.64\%$ & $98.59\%$ & $95.66\%$ & $95.78\%$ & $94.70\%$ & $49.99$\\
\textbf{\texttt{HybridGDN-FLA} Ruiz (\texttt{INT8}, Ours)} & $\mathbf{12.4}$ & $171\mathrm{s}$ & $\mathbf{98.78\%}$ & $\mathbf{99.32\%}$ & $\mathbf{99.39\%}$ & $\mathbf{98.47\%}$ & $\mathbf{98.44\%}$ & $\mathbf{98.29\%}$ & $\mathbf{5.92}$\\\midrule
\multicolumn{10}{@{}l}{\textit{\texttt{Qwen3.5-9B} ($24$ GDN layers, $55{,}296$ evaluated token positions across five long-context domains)}}\\
\emph{Dense \texttt{FP32} Oracle} & $48.0$ & --- & \emph{100.00\%} & \emph{100.00\%} & \emph{100.00\%} & \emph{100.00\%} & \emph{100.00\%} & \emph{100.00\%} & \emph{0.00}\\
Naive 1D \texttt{Row-INT8} & $12.4$ & $\mathbf{226\mathrm{s}}$ & $94.87\%$ & $97.89\%$ & $97.57\%$ & $93.83\%$ & $92.64\%$ & $92.44\%$ & $87.01$\\
\texttt{SEED} $\bar{v}$ + SVD ($R{=}16$) & $12.4$ & $911\mathrm{s}$ & $95.11\%$ & $97.75\%$ & $97.75\%$ & $93.77\%$ & $93.40\%$ & $92.89\%$ & $97.02$\\
\texttt{SinkState} SVD ($R{=}18$) & $13.5$ & $910\mathrm{s}$ & $96.74\%$ & $98.62\%$ & $98.68\%$ & $95.69\%$ & $95.45\%$ & $95.25\%$ & $49.48$\\
\textbf{\texttt{HybridGDN-FLA} Ruiz (\texttt{INT8}, Ours)} & $\mathbf{12.4}$ & $261\mathrm{s}$ & $\mathbf{98.80\%}$ & $\mathbf{99.36\%}$ & $\mathbf{99.63\%}$ & $\mathbf{98.39\%}$ & $\mathbf{98.27\%}$ & $\mathbf{98.35\%}$ & $\mathbf{5.75}$\\
\bottomrule
\end{tabular*}
\end{table*}

\subsection{Single-Step and Closed-Loop Error Bounds}
\label{sec:bounds}
The first bound applies in normalized coordinates with exact scales. The second applies to a single recurrence driven by common inputs (Appendix~\ref{app:proofs}).
\begin{theorem}[Single-step normalized rounding bound]
\label{thm:single}
Let $S{=}D_r\widehat{S}D_c\in\mathbb{R}^{d_k\times d_v}$ with positive diagonal scales and $\max_{i,j}|\widehat{S}_{ij}|\le1$. With $b\ge2$, $Q_{\max}{=}2^{b-1}{-}1$, and exact scales, rounding $\widehat{S}$ to the nearest multiple of $1/Q_{\max}$ gives error at most $1/(2Q_{\max})$ per normalized entry. Reconstruction $\widetilde{S}{=}D_r\mathcal{Q}_b(\widehat{S})D_c$ satisfies $|\widetilde{S}_{ij}{-}S_{ij}|\le\frac{D_{r,i}D_{c,j}}{2Q_{\max}}$ and $\|(\widetilde{S}{-}S)^\top q\|_2 \le \frac{\sqrt{d_k d_v}}{2Q_{\max}}\|D_r\|_2\|D_c\|_2\|q\|_2$.
\end{theorem}
\begin{theorem}[State error under common recurrent inputs]
\label{thm:multi}
Consider two recurrences with the same initial state and the same inputs $(\hat{k}_t,v_t,\alpha_t,\beta_t)$ to $\mathcal{T}_t(S){=}\alpha_t(I{-}\beta_t\hat{k}_t\hat{k}_t^\top)S{+}\beta_t\hat{k}_t v_t^\top$. Assume $\|\hat{k}_t\|_2{=}1$, $\beta_t\in(0,2)$, and $0<\alpha_t{\le}1{-}\delta$ for $\delta\in(0,1)$. If one recurrence incurs quantization errors $\Xi_{mW}$ at boundaries of period $W\ge1$, its state error $E_T$ is zero for $T<W$. For $T\ge W$,
\[
\|E_T\|_2 \le \frac{\max_{1\le m\le\lfloor T/W\rfloor}\|\Xi_{mW}\|_2}{1-(1-\delta)^W}.
\]
\end{theorem}
The normalized bound is uniform over scale skew. The bound after reconstruction depends on the fitted scales, and relative error also depends on the entry magnitude. Bilateral Ruiz has lower measured weak-entry error than the 1D and SVD codecs in the reported skew sweep (Fig.~\ref{fig:bounds}b).

\subsection{Five-Domain Online Evaluation on \texttt{4B} and \texttt{9B}}
\label{sec:eval}
We quantize and reconstruct all 24 GDN states online at each $W{=}64$ boundary on fixed inputs from \texttt{MATH-500}, \texttt{HumanEval}, \texttt{LongBench-v2}, \texttt{HotpotQA}, and \texttt{MuSiQue}. Top-1 agreement is the fraction of positions where the compressed and uncompressed models predict the same next token. Macro agreement averages the five domains with equal weight. At each scale the archive contains $18{,}432$ MuSiQue positions and $9{,}216$ per other domain. The code release includes the archived metrics behind Table~\ref{tab:dual_scale} and an evaluation driver with different input construction. Exact reproduction of the table requires the original sample manifest and driver.

The 1D and SVD codecs agree with the uncompressed model on $97.6\%\text{--}98.7\%$ of positions in \texttt{MATH-500} and \texttt{HumanEval} and $91.6\%\text{--}95.8\%$ in the three document-heavy domains (Fig.~\ref{fig:bench}). \texttt{HybridGDN-FLA} achieves $98.78\%$ and $98.80\%$ macro agreement with below $6\times 10^{-3}$ nats mean KL drift at $12.4\,\mathrm{MiB}$. It takes $171$ and $261$ seconds on the two suites, a $3.5{\times}\text{--}4.6{\times}$ speedup over the tested online SVD codecs~\citep{jiang2026sinkstate,ma2026seed}. Generation results on a smaller sample are reported in Appendix~\ref{app:greedy_jitter}.

\subsection{Corollary: Unified Ruiz State--KV Compression}
\label{sec:cache_corollary}
\begin{table}[!b]\centering\footnotesize\setlength{\tabcolsep}{0pt}
\caption{\textbf{Online $W{=}64$ joint state--KV compression across the five domains of Table~\ref{tab:dual_scale} ($2\mathrm{K}$ unit MiB $\downarrow$, Top-1 agreement $\uparrow$, KL $\downarrow$ in $10^{-3}$ nats).}}
\label{tab:hybrid_cache_corollary}
\begin{tabular*}{\linewidth}{@{\extracolsep{\fill}}lrrr@{}}\toprule
Joint Codec ($2\mathrm{K}$, $W{=}64$) & MiB $\downarrow$ & \textbf{4B/9B Ag.}$\uparrow$ & KL $\downarrow$\\\midrule
\emph{Dense (\texttt{FP32}+\texttt{BF16})} & $112.0$ & \emph{100/100\%} & \emph{0.0/0.0}\\
\texttt{Ruiz-8b} + \texttt{PerTok} 4b & $28.9$ & $89.35/91.86\%$ & $149.8/100.9$\\
\texttt{Ruiz-8b} + \texttt{KIVI} 4b & $30.4$ & $97.67/97.81\%$ & $15.0/17.6$\\
\textbf{Ours (\texttt{Ruiz} 8b + 4b)} & $\mathbf{30.6}$ & $\mathbf{97.89/98.13\%}$ & $\mathbf{13.4/12.6}$\\\midrule
\texttt{Ruiz-8b} + \texttt{PerTok} 2b & $20.9$ & $1.47/1.67\%$ & $9015/9085$\\
\texttt{Ruiz-8b} + \texttt{KIVI} 2b & $22.4$ & $90.55/92.05\%$ & $142.6/119.2$\\
\textbf{Ours (\texttt{Ruiz} 8b + 2b)} & $\mathbf{22.6}$ & $\mathbf{92.48/93.27\%}$ & $\mathbf{114.5/96.3}$\\
\bottomrule
\end{tabular*}
\end{table}
Engines such as \texttt{FlashStates}~\citep{li2026flashstates} can snapshot both the 24-layer recurrent state ($48.0\,\mathrm{MiB}$) and the eight-layer \texttt{BF16} KV cache ($64.0\,\mathrm{MiB}$ per $2\mathrm{K}$ tokens). Both read from the uncentered stream $h_\ell$ (\S\ref{sec:sparse}, \S\ref{sec:cross}). In our comparison, symmetric per-token 2-bit KV quantization yields $1.47\%/1.67\%$ next-token agreement. \texttt{KIVI}~\citep{liu2024kivi} accounts for channel-wise Key offsets but leaves token-level Key spikes and quantizes Values across uncentered channels (see Appendix~\ref{app:hybrid_cache_details}).

Causal running-mean subtraction and three-step bilateral $\ell_\infty$ Ruiz scaling address these two sources of skew in $(K,V)$ across the eight attention layers. Paired with the recurrent codec, this reduces the $2\mathrm{K}$ payload from $112.0\,\mathrm{MiB}$ to $30.6\,\mathrm{MiB}$ at 4 bits or $22.6\,\mathrm{MiB}$ at 2 bits. Macro top-1 agreement is higher than \texttt{KIVI} at both bit widths and both model scales under this protocol.

\section{Discussion and Conclusion}
\label{sec:discussion}
\label{sec:conclusion}

\textbf{Design implications.} In the tested hybrids, separating two-tap query shifts from scalar state gates improves the Web+Python objective (\S\ref{sec:training}). Continuous upstream state transport helps sparse chunk routing and supports sharing a KV cache after source-key construction (\S\ref{sec:sparse}). Scaling both axes before quantizing the whole recurrent state improves fidelity on the reported document inputs (\S\ref{sec:biopsy}--\S\ref{sec:compression}). Appendix~\ref{app:discussion} discusses how these observations relate to other architectures.

\textbf{Conclusion.} The retrieval probes show how upstream RNNs construct source keys through \texttt{lag-1} shifts and \texttt{lag-0} state transport, enabling downstream attention to read the associated values. This division motivates \textbf{\texttt{ShortConv-2 + Q-Split}} and the \textbf{\texttt{HybridGDN-FLA}} codec. The joint codec reduces the stored payload per $2\mathrm{K}$ tokens by $3.7{\times}\text{--}5.0{\times}$ in the evaluated configuration.

\clearpage
\section*{Impact Statement}
This paper advances the mechanistic understanding and serving efficiency of hybrid sequence models. The proposed codec reduces recurrent state storage and avoids online singular-value decompositions. Its effects on model predictions are measured separately on fixed inputs and on a small set of generation tasks. There are many potential societal consequences of our work, none of which require specific highlighting here.

\bibliography{references}
\bibliographystyle{icml2027}

\newpage
\appendix
\onecolumn
\setlength{\parfillskip}{0pt plus 0.72\textwidth}
\section{Model Configurations, Probe Protocols, and Gate Accounting}
\label{app:setup}

\subsection{Experimental Tiers and Pretraining Recipes}
Our empirical analysis spans four complementary model tiers designed to connect exact mechanistic interventions in controlled models with 30K-step pretraining and released multi-billion-parameter checkpoints:
\begin{enumerate}[leftmargin=*,itemsep=2pt]
\item \textbf{Controlled $3{:}1$ Memory--Attention Suites (5 seeds, 42--46):} Four-layer and eight-layer hybrids interleaving three local recurrent or sliding-window blocks before each global attention receiver ($d{=}128$, $H{=}4$ heads, FFN width $256$, AdamW learning rate $1.5\times 10^{-3}$, weight decay $0.01$, batch size $32$). Evaluations use $128\text{--}256$ paired prompts per condition and seed across short/long associative recall, shared-anchor contextual disambiguation, distance-4 twin disambiguation, and stride-8 phase sensitivity.
\item \textbf{30K-Step Pretrained 79M and 318M Hybrids:} Pretrained from scratch on packed $1{,}024$-token OpenWebText sequences (GPT-2 tokenizer, AdamW $\beta{=}(0.9,0.95)$, peak learning rate $3\times 10^{-4}$ cosine-decayed to $3\times 10^{-5}$):
  \begin{itemize}[leftmargin=*,nosep]
  \item \emph{79M scale:} $8$ layers ($[\text{Local}{\times}3,\text{FullAttn}]^2$), $d{=}512$, $8$ heads ($d_h{=}64$), effective batch $64$ ($\approx 1.97\mathrm{B}$ training tokens), comparing DeltaNet hybrids, sliding-window hybrids ($W\in\{2,4,8,16\}$), and uniform full-attention Transformers across $3$ seeds.
  \item \emph{318M scale:} $16$ layers ($[\text{Local}{\times}3,\text{FullAttn}]^4$), $d{=}1024$, $16$ heads ($d_h{=}64$), effective batch $128$ ($\approx 3.93\mathrm{B}$ training tokens), evaluating held-out OpenWebText and GitHub Python perplexity ($3.07\mathrm{M}$ evaluation tokens) as well as source-window tap lesions and native \texttt{ShortConv-2} vs.\ \texttt{ShortConv-4} pretraining.
  \end{itemize}
\item \textbf{5-Seed Real-Corpus \texttt{GDN} vs.\ \texttt{KDA} vs.\ \texttt{GDN-2} Suite (Seeds 42--46):} Eight-layer $3{:}1$ hybrids ($6$ recurrent mixer layers + $2$ global attention receivers, $d{=}256$, $H{=}4$, $d_k{=}d_v{=}64$, $1{,}200$ steps on interleaved OpenWebText + GitHub Python corpus, $101.6\mathrm{K}$ held-out evaluation tokens) comparing standard \texttt{GDN} ($k{=}4$), \texttt{KDA} ($k{=}4$)~\citep{kimi2025linear}, \texttt{GDN-2} ($k{=}4$)~\citep{hatamizadeh2026gdn2}, and width-2 query-shift-decoupled \texttt{GDN} (\texttt{ShortConv-2 + Q-Split}) under identical optimizer, batch order, and non-gate backbone weights.
\item \textbf{Native Released \texttt{Qwen3.5-4B} and \texttt{Qwen3.5-9B}:} Both released checkpoints~\citep{qwen35model,qwen35_9b_model} stack $32$ layers in eight contiguous $3{:}1$ stages ($[\text{GDN}{\times}3,\text{FullAttn}]^8$, i.e., $24$ GDN layers at indices $\ell\notin\{3,7,\ldots,31\}$ and $8$ GQA full-attention layers at $\ell\in\{3,7,\ldots,31\}$):
  \begin{itemize}[leftmargin=*,nosep]
  \item \texttt{Qwen3.5-4B}: residual width $d{=}2560$, tied embeddings, GDN heads $H_k{=}16, H_v{=}32$ ($d_k{=}d_v{=}128$, $2{:}1$ wide-value ratio), attention heads $16\mathrm{Q}{:}4\mathrm{KV}$ ($d_{\mathrm{attn}}{=}256$).
  \item \texttt{Qwen3.5-9B}: residual width $d{=}4096$, untied \texttt{lm\_head}, identical GDN state geometry $H_k{=}16, H_v{=}32$ ($d_k{=}d_v{=}128$, yielding the same $24\times 32\times 128\times 128\times 4\,\mathrm{B} = 48.0\,\mathrm{MiB}$ \texttt{FP32} recurrent state per sequence), attention heads $16\mathrm{Q}{:}4\mathrm{KV}$ ($d_{\mathrm{attn}}{=}256$).
  \end{itemize}
\end{enumerate}

The code release includes archived measurements and reduced experiment drivers. For example, the public Web+Python gating driver uses a smaller backbone and a shorter training schedule than the run in Table~\ref{tab:recall_split}. The public state-spectrum probe uses short alternate inputs. Exact reproduction of the reported runs requires the original run configurations and input manifests.

\subsection{Formal Probe Definitions and Restoration Metrics}
\label{app:probes}
Let $c = A\,B_1 \ldots C\,D_1 \ldots A_q$ denote a clean retrieval prompt in which target value $B$ appears immediately after cue $A$ at historical source position $s{=}B_1$, distractor value $D$ appears after cue $C$ at $D_1$, and query $A_q$ requests $B$ at final position $q$. Let $m = z_B(q) - z_D(q)$ denote the target-minus-distractor output logit margin. For any layer $\ell$ and token position $p$, let $u_\ell^c(p) = h_\ell^c(p) - h_{\ell-1}^c(p)$ and $u_\ell^d(p) = h_\ell^d(p) - h_{\ell-1}^d(p)$ denote the residual updates under clean prompt $c$ and counterfactual donor $d$:
\begin{itemize}[leftmargin=*,nosep,topsep=2pt]
\item \textbf{\texttt{lag-}$\tau$ \carry\ probe:} Donor $d$ replaces only the token $\tau$ steps before $B_1$ ($x_{B_1-\tau}\mapsto x'_{B_1-\tau}$, with $\tau{=}1$ testing immediate predecessor shifting) and patches the RMS-matched donor update $\widetilde{u}_\ell^d(B_1)$ into clean run $c$ exclusively at position $p{=}B_1$. Positive margin drop $\Delta m_\ell(B_1) = m_{\mathrm{clean}} - m_{\mathrm{patched}}$ quantifies causal Key preparation at layer $\ell$.
\item \textbf{\match\ probe:} Donor $d$ swaps historical associations ($A\,B_1\ldots C\,D_1 \mapsto C\,B_1\ldots A\,D_1$) while keeping query $A_q$ fixed, and patches $\widetilde{u}_\ell^d(q)$ at query position $p{=}q$.
\item \textbf{Receiver Subspace Restoration ($+K_{B_1}, +V_{B_1}, +Q_q$):} After corrupting upstream \carry\ at the source window ($m_{\mathrm{corrupt}}$), we run the corrupted forward pass and overwrite a single projected tensor inside the global attention receiver---either the historical target key $K_{B_1}$, target value $V_{B_1}$, or query $Q_q$---with its cached clean value ($m_{\mathrm{restored}}$). Fractional recovery is $(m_{\mathrm{restored}} - m_{\mathrm{corrupt}})/(m_{\mathrm{clean}} - m_{\mathrm{corrupt}})$.
\end{itemize}

\subsection{Gate Parameter Accounting: \texttt{GDN} vs.\ \texttt{KDA} vs.\ \texttt{GDN-2}}
\label{app:gate_params}
In a 24-layer GDN backbone at \texttt{Qwen3.5-9B} dimensions ($d{=}4096$, $H_k{=}16, H_v{=}32, d_k{=}d_v{=}128$, so key width $D_k{=}2048$ and value width $D_v{=}4096$):
\begin{itemize}[leftmargin=*,nosep,topsep=2pt]
\item \textbf{Standard \texttt{GDN} and \texttt{GDN (ShortConv-2 + Q-Split)}:} Per head scalar decay $a_t\in\mathbb{R}^{H_v}$ and scalar erase/write step $\beta_t\in\mathbb{R}^{H_v}$ require projections $d\to 2H_v$ ($4096\times 64 = 262{,}144$ params/layer), totaling $\mathbf{6.29\mathrm{M}}$ gate parameters across 24 layers ($0$ extra gate parameters for \texttt{ShortConv-2 + Q-Split}, which actually \emph{removes} $2\times 8192 = 16{,}384$ tap weights/layer).
\item \textbf{\texttt{KDA}~\citep{kimi2025linear}:} Replaces scalar decay with per-key-channel decay $\mathbf{g}_t\in\mathbb{R}^{H_v\times d_k}$ ($4096$ dims) via low-rank/full projection plus scalar $\beta_t\in\mathbb{R}^{H_v}$; full projection ($4096\times 4128 = 16.91\mathrm{M}$/layer) totals $\mathbf{405.8\mathrm{M}}$ parameters ($64.5{\times}$ GDN; even a rank-$128$ bottleneck still costs $25.6\mathrm{M}$, $4.1{\times}$ GDN).
\item \textbf{\texttt{GDN-2}~\citep{hatamizadeh2026gdn2}:} Parameterizes channel-wise forget $\mathbf{g}_t\in\mathbb{R}^{H_v d_k}$ ($4096$), channel-wise erase $\mathbf{b}_t\in\mathbb{R}^{H_v d_k}$ ($4096$), and channel-wise write $\mathbf{w}_t\in\mathbb{R}^{H_v d_v}$ ($4096$), costing $4096\times 12288 = 50.33\mathrm{M}$/layer or $\mathbf{1{,}208.0\mathrm{M}}$ parameters across 24 layers ($192{\times}$ GDN).
\end{itemize}

\section{Complete Mathematical Proofs}
\label{app:proofs}

\subsection{Proof of Proposition~\ref{prop:horizon} (Stateless Pre-Read Horizon Ceiling)}
\label{app:proof_horizon}
Let $x_{1:T}$ be an input sequence fed into $L$ stateless causal local layers of receptive window $W \ge 1$ (offsets $\{0,1,\ldots,W{-}1\}$, such as sliding-window attention or causal depthwise convolutions with no recurrent state) preceding global attention. By induction on layer index $\ell \in \{1,\ldots,L\}$: for $\ell{=}1$, token representation $h_1(t)$ is a deterministic function of $x_{t-(W-1):t}$; if $h_{\ell-1}(s)$ depends only on $x_{s-(\ell-1)(W-1):s}$ for all $s$, then $h_\ell(t) = \Phi_\ell(h_{\ell-1}(t-(W-1):t))$ depends only on $x_{t-\ell(W-1):t}$. Setting $\ell{=}L$ shows that every source key $K_{B_1} = W_K h_L(B_1)$ is invariant to tokens strictly prior to $B_1 - L(W{-}1)$.

Consider twin prompts $(x,x')$ with two candidate records $(c_1,\ldots,w,y_1)$ at $B_1$ and $(c_2,\ldots,w,y_2)$ at $B_2$, with $y_1\ne y_2$. Swapping only the cues $c_1,c_2$ leaves the local inputs at $B_1,B_2,q$ unchanged if both swapped positions lie outside all three pre-read receptive fields. The downstream reader receives these invariant representations as its complete prompt-dependent input. Its predictions must therefore be identical on the two prompts, including when several downstream layers process those representations. Since the target is $y_1$ for one prompt and $y_2$ for the other, at most one answer is correct per pair.\qed

\subsection{Proof of Proposition~\ref{prop:saddle} (State Shortcut and Shift Threshold)}
\label{app:proof_saddle}
Consider the coupled regularized objective modeling competition between a direct intra-layer \texttt{lag-0} state readout $u\in\mathbb{R}$ and a three-stage cross-layer induction path $\theta_1\theta_2\theta_3$ ($\theta\in\mathbb{R}^3$) fitting positive target covariance $y > 0$:
\begin{equation}
  \mathcal{J}(u,\theta) = \tfrac{1}{2}(y - u - \theta_1\theta_2\theta_3)^2 + \tfrac{\mu}{2}u^2 + \tfrac{\lambda}{2}\sum_{i=1}^3 \theta_i^2,
\end{equation}
for $y,\mu,\lambda > 0$. Here smaller $\mu > 0$ corresponds to higher intra-layer \texttt{lag-0} state retention/gain (making state readout $u$ cheaper). Since $\mathcal{J}$ is strictly convex quadratic in $u$ for any fixed $\theta$, setting $\partial_u\mathcal{J} = -(y - u - \theta_1\theta_2\theta_3) + \mu u = 0$ yields the unique fast-timescale state optimum:
\begin{equation}
  u^*(\theta) = \frac{y - \theta_1\theta_2\theta_3}{1 + \mu}.
\end{equation}
At $u^*(\theta)$, the unregularized residual remaining to drive the cross-layer parameters $\theta$ shrinks to $y - u^*(\theta) - \theta_1\theta_2\theta_3 = \frac{\mu}{1+\mu}(y - \theta_1\theta_2\theta_3)$. Substituting $u^*(\theta)$ back into $\mathcal{J}(u,\theta)$ gives the reduced cross-layer potential:
\begin{equation}
  \widetilde{\mathcal{J}}(\theta) = \frac{\mu}{2(1+\mu)}(y - \theta_1\theta_2\theta_3)^2 + \frac{\lambda}{2}\sum_{i=1}^3 \theta_i^2.
\end{equation}
At the unformed induction origin $\theta = (0,0,0)$, $\nabla_\theta \widetilde{\mathcal{J}}(0) = 0$ and $\nabla^2_\theta \widetilde{\mathcal{J}}(0) = \operatorname{diag}(\lambda,\lambda,\lambda) \succ 0$, trapping gradient flow in a strict local minimum. Now suppose local predecessor shift seeding fixes $\theta_1 = \Theta_1 \ne 0$. Evaluating the $2\times 2$ Hessian of $\widetilde{\mathcal{J}}$ with respect to $(\theta_2,\theta_3)$ at $(\theta_2,\theta_3)=(0,0)$ yields:
\begin{equation}
  \nabla^2_{(\theta_2,\theta_3)}\widetilde{\mathcal{J}}(\Theta_1,0,0) =
  \begin{bmatrix}
    \lambda & -\frac{\mu}{1+\mu}y\Theta_1 \\
    -\frac{\mu}{1+\mu}y\Theta_1 & \lambda
  \end{bmatrix},
\end{equation}
whose eigenvalues are $\nu_{\pm} = \lambda \pm \frac{\mu}{1+\mu}y|\Theta_1|$. A negative-curvature escape direction ($\nu_- < 0$) exists if and only if
\begin{equation}
  |\Theta_1| > \Theta_{\mathrm{crit}}(\mu) := \frac{\lambda(1+\mu)}{\mu y} = \frac{\lambda}{y}\!\left(1 + \frac{1}{\mu}\right).
\end{equation}
Because $\frac{\partial \Theta_{\mathrm{crit}}}{\partial \mu} = -\frac{\lambda}{\mu^2 y} < 0$, making the shortcut cheaper ($\mu\downarrow 0$) raises the shift threshold for negative curvature in the seeded slice.\qed

\subsection{Proof of Theorem~\ref{thm:single} (Single-Step Normalized Rounding Bound)}
\label{app:proof_thm1}
Fix positive row factors $D_{r,i}$. In exact arithmetic we can obtain $\max_{i,j}|\widehat{S}_{ij}|\le 1$ by choosing $D_{c,j}=\max_i (|S_{ij}|/D_{r,i})$ for each nonzero column. A zero column may use any positive factor. The head peak may be absorbed into either diagonal factor. Ruiz iterations determine the row factors in our codec, and a final column normalization gives this entrywise range in exact arithmetic.

The grid on $[-1,1]$ has spacing $1/Q_{\max}$. Every entry is within half a step of a representable point, so $\delta\widehat{S}=\mathcal{Q}_b(\widehat{S})-\widehat{S}$ satisfies $|\delta\widehat{S}_{ij}|\le 1/(2Q_{\max})$. From $\widetilde{S}-S=D_r\delta\widehat{S}D_c$,
\begin{equation}
  |\widetilde{S}_{ij} - S_{ij}| = D_{r,i} D_{c,j} |\delta\widehat{S}_{ij}| \le \frac{D_{r,i} D_{c,j}}{2 Q_{\max}}.
\end{equation}
For any query vector $q \in \mathbb{R}^{d_k}$, submultiplicativity and $\|\delta\widehat{S}\|_2 \le \|\delta\widehat{S}\|_F \le \frac{\sqrt{d_k d_v}}{2Q_{\max}}$ yield:
\begin{align}
  \|(\widetilde{S} - S)^\top q\|_2 &= \|D_c (\delta\widehat{S})^\top D_r q\|_2 \nonumber\\
  &\le \|D_c\|_2 \|\delta\widehat{S}\|_2 \|D_r\|_2 \|q\|_2 \nonumber\\
  &\le \frac{\sqrt{d_k d_v}}{2 Q_{\max}} \|D_r\|_2 \|D_c\|_2 \|q\|_2.\quad\qed
\end{align}
For $b{=}8$, the normalized absolute error bound is $1/254$. A small nonzero entry may round to zero, yielding $100\%$ relative error. The practical codec stores rounded \texttt{FP16} scales and clips the integer values to their representable range (Appendix~\ref{app:algo}).

\subsection{Proof of Theorem~\ref{thm:multi} (State Error under Common Recurrent Inputs)}
\label{app:proof_thm2}
For the proof, use the transpose convention $S_t\in\mathbb{R}^{d_v\times d_k}$, which leaves spectral norms unchanged. Both recurrences use the same transition $\mathcal{T}_t(S)=\alpha_tS(I-\beta_t\hat{k}_t\hat{k}_t^\top)+\beta_tv_t\hat{k}_t^\top$ at step $t$. In the compressed recurrence, $\widetilde{S}_t=\mathcal{T}_t(\widetilde{S}_{t-1})+\Xi_t$ with $\Xi_t=0$ away from boundaries. At a boundary, $\Xi_{mW}$ is the reconstruction error of $\mathcal{T}_{mW}(\widetilde{S}_{mW-1})$. Under the exact-scale hypotheses of Theorem~\ref{thm:single}, its spectral norm is bounded by $\frac{\sqrt{d_kd_v}}{2Q_{\max}}\|D_r^{(mW)}\|_2\|D_c^{(mW)}\|_2$.

Define the closed-loop state error $E_t := \widetilde{S}_t - S_t$ with $E_0 = 0$. Subtracting $S_t = \mathcal{T}_t(S_{t-1})$ from $\widetilde{S}_t$ cancels the inhomogeneous write term $\beta_t v_t \hat{k}_t^\top$ identically:
\begin{equation}
  E_t = \alpha_t E_{t-1}\big(I - \beta_t \hat{k}_t \hat{k}_t^\top\big) + \Xi_t.
\end{equation}
Because $\hat{k}_t\hat{k}_t^\top$ is an orthogonal projector, $P_t=I-\beta_t\hat{k}_t\hat{k}_t^\top$ has eigenvalue $1-\beta_t$ along $\hat{k}_t$ and eigenvalue $1$ on its orthogonal complement. The hypothesis $\beta_t\in(0,2)$ gives $\|P_t\|_2\le1$. Taking spectral norms gives
\begin{equation}
  \|E_t\|_2 \le \alpha_t \|E_{t-1}\|_2 \|P_t\|_2 + \|\Xi_t\|_2 \le (1 - \delta)\|E_{t-1}\|_2 + \|\Xi_t\|_2.
\end{equation}
There is no injection before $W$, so $E_T=0$ for $T<W$. Otherwise, put $M=\lfloor T/W\rfloor$ and use $T-mW\ge(M-m)W$ to bound the unrolled recurrence:
\begin{align}
  \|E_T\|_2 &\le \sum_{m=1}^{M} (1-\delta)^{T - mW} \|\Xi_{mW}\|_2 \nonumber\\
  &\le \max_{1\le m\le M}\|\Xi_{mW}\|_2 \sum_{j=0}^{M-1} \big((1-\delta)^W\big)^j \nonumber\\
  &\le \frac{\max_{1\le m\le M} \|\Xi_{mW}\|_2}{1 - (1-\delta)^W}.\quad\qed
\end{align}

\section{Extended Ablations on Key Composition, State Spectrum, and Lightweight Receivers}
\label{app:ablations}

\subsection{Conjugate Shift Algebra, Mixing Ratios, and \texttt{ShortConv-2} Pruning}
Unrolling two steps of Eq.~\eqref{eq:gdn_rule} at source slot $B_1$ exposes the algebraic symmetry underlying Section~\ref{sec:two_arms}'s conjugate shift specialization~\citep{jiang2026circuit}:
\begin{equation}
  o_{B_1} \approx g_{B_1}\odot\Big(\underbrace{\beta_{B_1}(\hat{k}_{B_1}^\top \hat{q}_{B_1}) \tilde{v}_{B_1}}_{\text{Route V ($2{:}1$ wide-$V$): }w_1^{(v)}} + \;\alpha_{B_1}\alpha_{B_1-1}S_{B_1-2}^\top\hat{q}_{B_1} + \underbrace{\alpha_{B_1}\beta_{B_1-1}(\hat{k}_{B_1-1}^\top \hat{q}_{B_1}) \tilde{v}_{B_1-1}}_{\text{Route Q ($1{:}1$ equal-width): }w_1^{(q)}}\Big).
  \label{eq:conjugate}
\end{equation}
Tables~\ref{tab:app_lag1} and~\ref{tab:lag1_summary} report extended controlled and pretrained ablations supporting Section~\ref{sec:two_arms}. Across 79M and 318M DeltaNet hybrids ($1{:}1$ head width), inference-time removal of query historical taps (\texttt{Q lag-1..3 = 0}) severely degrades disambiguation, whereas removing value historical taps (\texttt{V lag-1..3 = 0}) leaves accuracy intact; in $2{:}1$ wide-value \texttt{Qwen3.5-4B}, this specialization flips conjugately onto the wide value pathway (Eq.~\eqref{eq:conjugate}). Holding global KV budget at $25\%$ ($3{:}1$ contiguous) outperforms interleaved $1{:}1$ ($50\%$ KV) by $+23.0\,\mathrm{pp}$ on shared-anchor disambiguation because three consecutive local layers compose $\texttt{lag-1}\circ\texttt{lag-1}\circ\texttt{lag-1}$ before global key projection.

\begin{table}[!h]\centering\small\setlength{\tabcolsep}{0pt}
\caption{\textbf{Extended \texttt{lag-1} tap lesions and mixing-ratio topologies ($1{:}1$, $3{:}1$, $7{:}1$).}}
\label{tab:app_lag1}
\begin{tabular*}{0.88\linewidth}{@{\extracolsep{\fill}}lrrrr@{}}\toprule
Model \& Intervention & Attn KV & 1-Hop & Disamb. & Far / Code\\\midrule
5-Seed $1{:}1$ Interleaved ($[\text{GDN},\text{Attn}]^4$) & $50\%$ & $92.8\%$ & $70.0\%$ & $52.5\%$\\
5-Seed $\mathbf{3{:}1}$ \textbf{Contiguous} ($[\text{GDN}^3,\text{Attn}]^2$) & $\mathbf{25\%}$ & $\mathbf{94.1\%}$ & $\mathbf{93.0\%}$ & $\mathbf{68.8\%}$\\
5-Seed $7{:}1$ Contiguous ($[\text{GDN}^7,\text{Attn}]$) & $12.5\%$ & $89.4\%$ & $90.2\%$ & $64.1\%$\\\midrule
\texttt{Qwen3.5-4B}: Intact 3-layer triplet shifts & $25\%$ & $100.0\%$ & $100.0\%$ & $100.0\%$\\
\texttt{Qwen3.5-4B}: Truncate to 2 shifts / triplet & $25\%$ & $96.9\%$ & $81.2\%$ & $78.1\%$\\
\texttt{Qwen3.5-4B}: Truncate to 1 shift / triplet & $25\%$ & $82.8\%$ & $43.8\%$ & $40.6\%$\\
\bottomrule
\end{tabular*}
\end{table}

\begin{table}[!h]\centering\small\setlength{\tabcolsep}{0pt}
\caption{\textbf{Held-out perplexity ($\downarrow$) of \texttt{ShortConv-2} vs.\ \texttt{ShortConv-4} and tap ablations in \texttt{Qwen3.5-4B} and 318M pretraining.}}
\label{tab:lag1_summary}
\begin{tabular*}{0.88\linewidth}{@{\extracolsep{\fill}}lrrrr@{}}\toprule
Model \& Convolution Kernel & Web & Python & Near ID & Far ID\\\midrule
\texttt{Qwen3.5-4B}: Full \texttt{ShortConv-4} & $17.70$ & $5.36$ & $3.73$ & $1.85$\\
\texttt{Qwen3.5-4B}: Zero-shot \texttt{ShortConv-2} & $18.57$ & $5.77$ & $3.84$ & $1.92$\\
\texttt{Qwen3.5-4B}: Ablate \texttt{lag-1} tap & $306.52$ & $174.01$ & $20.44$ & $88.82$\\
\texttt{Qwen3.5-4B}: Ablate $V$ \texttt{lag-0} tap & $439.16$ & $85.22$ & $7.47$ & $20.75$\\\midrule
318M Pretrain: Standard \texttt{ShortConv-4} & $35.17$ & $9.50$ & $\mathbf{5.02}$ & $26.10$\\
318M Pretrain: \textbf{Native \texttt{ShortConv-2}} & $\mathbf{25.76}$ & $\mathbf{5.47}$ & $6.05$ & $\mathbf{16.58}$\\
\bottomrule
\end{tabular*}
\end{table}

\subsection{Multi-Step Autoregressive Rollout, Sub-$10\,\mathrm{MiB}$ Event-Driven Ruiz, and \texttt{STEPQuant} Comparison}
\label{app:stepquant_rollout}
While Section~\ref{sec:compression} focuses on our clean, uniform byte-aligned \texttt{INT8} bilateral Ruiz codec ($12.4\,\mathrm{MiB}$, $3.88{\times}$ compression), here we examine sub-$10\,\mathrm{MiB}$ ($6$-bit-tier) compression, hardware data layout regularity, and multi-step autoregressive error accumulation alongside concurrent calibrated \texttt{STEPQuant}~\citep{yao2026stepquant}. Tables~\ref{tab:lag0_cross} and~\ref{tab:rollout_256} evaluate storage footprint ($\mathrm{MiB}\downarrow$), runtime speed ($\mathrm{s}\downarrow$), weak \texttt{lag-0} channel error ($\downarrow$), long-context retrieval agreement ($\uparrow$), five-domain Macro Top-1 agreement ($\uparrow$), and $256$-step free-running iterative position agreement (\texttt{PosMatch} $\uparrow$):
\begin{enumerate}[leftmargin=*,nosep,topsep=2pt]
\item \textbf{Bilateral equilibration vs.\ half-step row scaling + least squares:} \texttt{STEPQuant}'s row rule $r_i{=}m_i^{1/2}w_i^{-1/2}$ executes a single half-step pass without iterating back to rows, leaving $\mathcal{O}(\sqrt{\kappa})$ skew ($100.0\%$ weak-entry wipeout at $6$ bits and $28.78\%$ at $8$ bits when $\kappa{=}10^4$, vs.\ $2.45\%$ and $0.60\%$ for bilateral Ruiz) while incurring two iterative weighted least-squares (\texttt{LS}) passes at every boundary.
\item \textbf{On-chip event horizon vs.\ static calibrated DP + \texttt{FP16} pivots (Table~\ref{tab:lag0_cross}):} \texttt{STEPQuant} calibrates fixed per-head $\{4,6,8\}$ bitwidths plus $11$ permanent \texttt{FP16} pivot heads offline ($9.55\,\mathrm{MiB}$ at $6$ bits; $12.55\,\mathrm{MiB}$ at $8$ bits), which cannot adapt when a head switches online between clause-boundary resets and persistent entity transport. Reading only on-chip chunk retention $\alpha_c{=}\exp(\sum_{t=1}^W g_t)$ and relative state norm $e_c$ (\texttt{mode="event\_468"}), our calibration-free event-driven $6$-bit Ruiz ($9.15/9.19\,\mathrm{MiB}\approx 9.2\,\mathrm{MiB}$, $5.24{\times}$ compression) uses $0.4\,\mathrm{MiB}$ \emph{less} memory with zero static head tables, zero \texttt{LS}, and zero \texttt{FP16} pivots, cutting $5\mathrm{K}$ weak-channel error by $60\%$ ($2.93\%/3.46\%$ vs.\ $7.25\%/9.14\%$), improving both long-context agreement ($98.24\%/98.22\%$ vs.\ $98.19\%/98.19\%$) and five-domain Macro agreement ($98.65\%/98.71\%$ vs.\ $98.62\%/98.68\%$), and running up to $1.44{\times}$ faster ($1.68{\times}$ faster at $8$ bits).
\item \textbf{Byte-aligned power-of-two coalescing and $256$-step closed-loop rollout (Table~\ref{tab:rollout_256}):} Mixing \texttt{INT4}, non-byte-aligned $3$-byte/$4$-element \texttt{INT6}, \texttt{INT8}, and scattered \texttt{FP16} pivots across heads within a layer fragments coalesced GPU loads and warp execution. Our power-of-two dual-slab variant (\texttt{mode="po2\_dual\_slab"}, $9.38\,\mathrm{MiB}$, $5.12{\times}$ compression) eliminates non-power-of-two packing entirely by partitioning each $32$-head layer via live output-projected retention $\psi_{b,h,c}{=}\alpha_{b,h,c}\sqrt{\|S_{b,h,c}\|_F\|W_{o,h}\|_F}$ into $16$ coalesced \texttt{INT8} carrier heads ($16\,\mathrm{KiB}$/head) and $16$ packed \texttt{INT4} transient heads ($8\,\mathrm{KiB}$/head, one threadblock per head, zero warp divergence). Crucially, whereas teacher-forced $W{=}64$ prefill injects ground-truth tokens into uncompressed global KV caches every step and masks recurrent drift, free-running $256$-step \texttt{<think>} decoding on \texttt{AIME-2025} and \texttt{MuSiQue} ($W_{\mathrm{dec}}{=}4$, $64$ consecutive HBM state roundtrips) compounds \texttt{STEPQuant}'s $\mathcal{O}(\sqrt{\kappa})$ and static-$4\mathrm{b}$ head errors: our byte-aligned \texttt{Po2} dual-slab ($9.4\,\mathrm{MiB}$) and uniform \texttt{INT8} Ruiz ($12.4\,\mathrm{MiB}$) extend exact prefix survival by $+13.0$ to $+59.1$ steps and boost $256$-step iterative position agreement (\texttt{PosMatch}) by $+3.85$ to $+10.89\,\mathrm{pp}$ at smaller footprints and lower decode latency.
\end{enumerate}

\begin{table}[!h]\centering\footnotesize\setlength{\tabcolsep}{0pt}
\caption{\textbf{Storage ($\mathrm{MiB}\downarrow$), five-domain suite runtime ($\mathrm{s}\downarrow$), $5\mathrm{K}$ weak \texttt{lag-0} channel error ($\downarrow$), long-context agreement ($\uparrow$; mean over \texttt{LongBench-v2}, \texttt{HotpotQA}, \texttt{MuSiQue}), and five-domain Macro agreement ($\uparrow$) on \texttt{Qwen3.5-4B} and \texttt{9B} ($W{=}64$).} All full-rank quantization codecs preserve rank $128$ ($>99.9\%$ $\|S\|_F^2$ kept), vs.\ rank $17\text{--}18$ ($98.1\text{--}98.6\%$) for \texttt{SEED}/\texttt{SinkState}.}
\label{tab:lag0_cross}
\begin{tabular*}{0.98\linewidth}{@{\extracolsep{\fill}}lrrrrr@{}}\toprule
Online State Codec ($W{=}64$) & MiB $\downarrow$ & 4B / 9B Time $\downarrow$ & 4B / 9B Weak Err $\downarrow$ & 4B / 9B LongCtx $\uparrow$ & \textbf{4B / 9B Macro $\uparrow$}\\\midrule
\emph{Dense \texttt{FP32} Oracle} & $48.0$ & --- & $0.00 / 0.00\%$ & \emph{100.00 / 100.00\%} & \emph{100.00 / 100.00\%}\\
\texttt{SinkState} SVD~\citep{jiang2026sinkstate} & $13.5$ & $787 / 910\mathrm{s}$ & $21.42 / 28.66\%$ & $95.38 / 95.46\%$ & $96.67 / 96.74\%$\\
Naive 1D \texttt{Row-INT8} & $12.4$ & $136 / 226\mathrm{s}$ & $9.69 / 10.51\%$ & $93.69 / 92.97\%$ & $95.32 / 94.87\%$\\
\texttt{SEED} $\bar{v}$+SVD~\citep{ma2026seed} & $12.4$ & $792 / 911\mathrm{s}$ & $6.93 / 8.55\%$ & $93.06 / 93.35\%$ & $94.92 / 95.11\%$\\\midrule
\texttt{STEPQuant} ($6$-bit + Pivots)~\citep{yao2026stepquant} & $9.6$ & $259 / 277\mathrm{s}$ & $7.25 / 9.14\%$ & $98.19 / 98.19\%$ & $98.62 / 98.68\%$\\
\textbf{Event-Driven Ruiz ($6$-bit, Ours, 0-cal.)} & $\mathbf{9.2}$ & $\mathbf{180 / 273\mathrm{s}}$ & $\mathbf{2.93 / 3.46\%}$ & $\mathbf{98.24 / 98.22\%}$ & $\mathbf{98.65 / 98.71\%}$\\\midrule
\texttt{STEPQuant} ($8$-bit + Pivots)~\citep{yao2026stepquant} & $12.6$ & $286 / 273\mathrm{s}$ & $1.11 / 1.29\%$ & $98.32 / 98.32\%$ & $98.75 / 98.78\%$\\
\textbf{Pure Bilateral Ruiz (\texttt{INT8}, Ours, 0-cal.)} & $\mathbf{12.4}$ & $\mathbf{171 / 261\mathrm{s}}$ & $\mathbf{0.72 / 0.84\%}$ & $\mathbf{98.40 / 98.34\%}$ & $\mathbf{98.78 / 98.80\%}$\\
\bottomrule
\end{tabular*}
\end{table}

\begin{table}[!h]\centering\footnotesize\setlength{\tabcolsep}{0pt}
\caption{\textbf{Closed-loop $256$-step free-running autoregressive \texttt{<think>} rollout on \texttt{Qwen3.5-4B} ($W_{\mathrm{dec}}{=}4$, zero teacher forcing) across \texttt{AIME-2025} Olympiad math and \texttt{MuSiQue} $20$-passage multi-hop QA.} State footprint ($\mathrm{MiB}\downarrow$), HBM data layout, exact prefix survival steps ($\uparrow$, out of $256$), $256$-step iterative position agreement (\texttt{PosMatch} $\uparrow$), and decode wall time ($\mathrm{s}\downarrow$, \texttt{AIME} / \texttt{MuSiQue}).}
\label{tab:rollout_256}
\begin{tabular*}{\linewidth}{@{\extracolsep{\fill}}lrlrrrrr@{}}\toprule
Rollout Codec ($W_{\mathrm{dec}}{=}4$) & MiB $\downarrow$ & Layout & AIME Pref $\uparrow$ & \textbf{AIME Pos $\uparrow$} & MuSiQ Pref $\uparrow$ & \textbf{MuSiQ Pos $\uparrow$} & Time $\downarrow$\\\midrule
\emph{Dense \texttt{FP32} Oracle} & $48.0$ & Uniform \texttt{FP32} & \emph{256.0} & \emph{100.00\%} & \emph{256.0} & \emph{100.00\%} & $96.6 / 103.2\mathrm{s}$\\
Naive 1D \texttt{Row-INT8} & $12.4$ & Uniform \texttt{INT8} & $64.9$ & $27.59\%$ & $71.2$ & $33.30\%$ & $98.2 / 106.7\mathrm{s}$\\\midrule
\texttt{STEPQuant} ($6$-bit + Pivots) & $9.6$ & \texttt{INT4/6/8}+\texttt{FP16} & $122.9$ & $49.07\%$ & $110.2$ & $52.20\%$ & $116.3 / 125.8\mathrm{s}$\\
\textbf{Po2 Dual-Slab Ruiz ($6$-bit, Ours)} & $\mathbf{9.4}$ & $\mathbf{\text{\texttt{INT8}}+\text{\texttt{INT4}}}$ & $\mathbf{137.4}$ & $\mathbf{54.59\%}$ & $\mathbf{133.9}$ & $\mathbf{56.05\%}$ & $\mathbf{112.4 / 121.4\mathrm{s}}$\\\midrule
\texttt{STEPQuant} ($8$-bit + Pivots) & $12.6$ & \texttt{INT8}+11 \texttt{FP16} & $148.5$ & $59.03\%$ & $118.9$ & $62.99\%$ & $118.2 / 126.6\mathrm{s}$\\
\textbf{Pure Bilateral Ruiz (\texttt{INT8}, Ours)} & $\mathbf{12.4}$ & \textbf{Uniform \texttt{INT8}} & $\mathbf{161.5}$ & $\mathbf{65.92\%}$ & $\mathbf{178.0}$ & $\mathbf{73.88\%}$ & $\mathbf{109.3 / 117.0\mathrm{s}}$\\
\bottomrule
\end{tabular*}
\end{table}

\subsection{Shared $\mu_h$ Co-Origin with \texttt{CSA}, Post-Binding KV Sharing, and Global NoPE}
\label{app:csa_details}
\begin{figure}[!h]\centering
\includegraphics[width=0.95\textwidth]{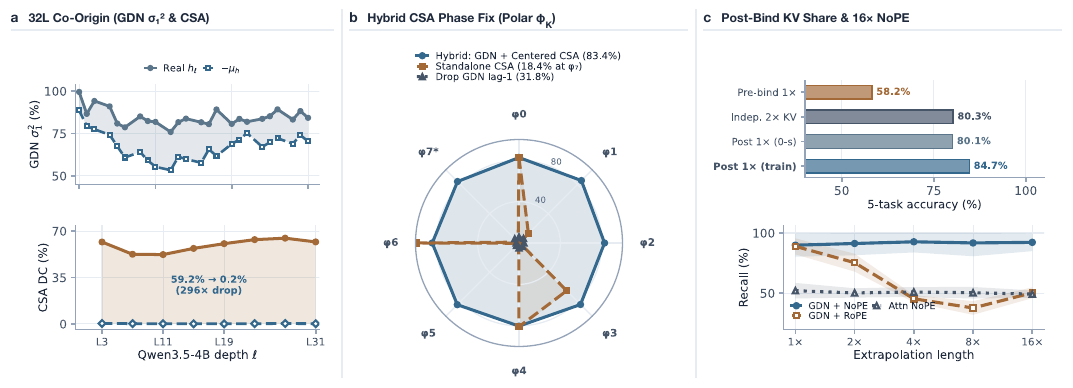}
\caption{\textbf{Shared $\mu_h$ co-origin of GDN $\sigma_1^2$ and \texttt{CSA} collapse, and lightweight receiver corollaries.} \textbf{a}: Simultaneous 32-layer residual-stream biopsy on \texttt{Qwen3.5-4B} showing upstream $\mu_h$ jointly inflates GDN dominant singular energy (top) and stride-8 \texttt{CSA} chunk-key DC bias, which vanishes under $-\mu_h$ centering (bottom). \textbf{b}: Polar recall across stride-8 phases $\phi_K$, where upstream continuous GDN bridging plus training-time $\mu_h$-centered \texttt{CSA} eliminates the boundary blind spot ($\phi_7^*$) of standalone \texttt{CSA}. \textbf{c}: Post-binding $1{\times}$ shared KV cache (top) and zero-shot Global NoPE length extrapolation (bottom).}
\label{fig:sparse}
\end{figure}

Figure~\ref{fig:sparse} and Table~\ref{tab:app_sparse} detail the receiver experiments in \S\ref{sec:sparse}. Chunked Sparse Attention (\texttt{CSA}~\citep{yuan2025nsa,zhu2026periodic}) pools $S$-token blocks into routing Keys $\bar{K}_b = \sum_{r=0}^{S-1}\alpha_{h,r}K_{bS+r}$. \texttt{RMSNorm} rescales without centering, allowing a nonzero token mean $\mu_h$ in the shared residual stream $h_\ell=h_{\ell-1}+\Delta_\ell$. Subtracting $\mu_h$ in the \texttt{Qwen3.5-4B} probes reduces both \texttt{CSA} summary-Key similarity and the GDN state sink (Fig.~\ref{fig:sparse}a). Continuous GDN shifts paired with $\mu_h$-centered \texttt{CSA} improve recall at the $\phi_K{=}S{-}1$ chunk boundary in the tested configuration (Fig.~\ref{fig:sparse}b). We also measure post-binding $1{\times}$ cross-layer KV sharing and Global NoPE length extrapolation (Fig.~\ref{fig:sparse}c).

\begin{table}[!h]\centering\small\setlength{\tabcolsep}{0pt}
\caption{\textbf{5-seed stride-8 \texttt{CSA} phase sensitivity and post-binding KV-sharing results.}}
\label{tab:app_sparse}
\begin{tabular*}{0.88\linewidth}{@{\extracolsep{\fill}}lrrrr@{}}\toprule
Receiver Configuration (5 Seeds) & Mean Acc & $\phi_K{=}7$ & Min Phase & Budget / Cov.\\\midrule
Standalone \texttt{CSA} Gate (no center)~\citep{zhu2026periodic} & $61.1\%$ & $18.4\%$ & $18.4\%$ & $4/8$ ($>70\%$)\\
GDN + Dense-Trained \texttt{CSA} (0-shot center) & $52.2\%$ & $48.9\%$ & $46.1\%$ & $0/8$ ($>70\%$)\\
GDN + Centered \texttt{CSA} (drop GDN \texttt{lag-1}) & $31.8\%$ & $24.2\%$ & $24.2\%$ & $0/8$ ($>70\%$)\\
\textbf{GDN + Training-Time $\mu_h$-Centered \texttt{CSA}} & $\mathbf{83.4\%}$ & $\mathbf{81.9\%}$ & $\mathbf{80.6\%}$ & $\mathbf{8/8}$ ($>70\%$)\\\midrule
Independent $2{\times}$ Global KV Cache & $80.3\%$ & $76.4\%$ & $74.8\%$ & $100\%$ KV\\
Pre-Binding $1{\times}$ Shared KV (Layer 0) & $58.2\%$ & $44.1\%$ & $41.6\%$ & $50\%$ KV\\
\textbf{Post-Binding $1{\times}$ Shared KV (Zero-Shot)} & $\mathbf{80.1\%}$ & $\mathbf{75.8\%}$ & $\mathbf{74.2\%}$ & $\mathbf{50\%}$ KV\\
\textbf{Post-Binding $1{\times}$ Shared KV (Co-Trained)} & $\mathbf{84.7\%}$ & $\mathbf{82.3\%}$ & $\mathbf{81.0\%}$ & $\mathbf{50\%}$ KV\\
\bottomrule
\end{tabular*}
\end{table}

\subsection{Five-Domain Breakdown of Unified Ruiz State--KV Compression}
\label{app:hybrid_cache_details}
Table~\ref{tab:app_hybrid_cache} reports the per-domain breakdown behind Section~\ref{sec:cache_corollary} (Table~\ref{tab:hybrid_cache_corollary}) on the exact five-domain online $W{=}64$ benchmark protocol of Table~\ref{tab:dual_scale} ($110{,}592$ evaluated token distributions across \texttt{MATH-500}, \texttt{HumanEval}, \texttt{LongBench-v2}, \texttt{HotpotQA}, and $20$-passage \texttt{MuSiQue} on \texttt{Qwen3.5-4B} and \texttt{9B}, zero calibration data and zero tunable hyperparameters). At each $W{=}64$ chunk boundary, all $24$ GDN states are compressed via uniform \texttt{HybridGDN-FLA Ruiz-INT8} ($12.4\,\mathrm{MiB}$), while completed $W{=}64$ KV chunks across all $8$ global attention layers are quantized in HBM (leaving the active $R{=}64$ chunk in SRAM, matching \texttt{KIVI}~\citep{liu2024kivi}):
\begin{enumerate}[leftmargin=*,nosep,topsep=2pt]
\item \textbf{Why symmetric per-token and asymmetric \texttt{KIVI} leave accuracy on the table in hybrids:} Because upstream residual mean $\mu_h$ projects strong channel-wise DC offsets $(\mu_K,\mu_V)$ across tokens ($24\text{--}29\%$ of NoPE key energy and up to $85.6\%$ of layer-$31$ value energy), symmetric per-token quantization wastes dynamic range on static offsets and collapses at $2$ bits ($1.47\%/1.67\%$). Official \texttt{KIVI} ($G{=}64$ asymmetric per-channel $K$ + per-token $V$) absorbs $K$'s channel offset, but (i)~leaves intra-chunk token-norm spikes un-equilibrated along $K$, and (ii)~quantizes $V$ per-token directly across uncentered $(\mu_V,\sigma_V)$ channels, degrading long-context multi-document agreement to $84.8\text{--}89.1\%$ (\texttt{4B}) and $88.1\text{--}90.4\%$ (\texttt{9B}) at $2$ bits.
\item \textbf{Unified causal DC-centered bilateral Ruiz on $(K,V)$.} We subtract the running channel mean $\bar{\mu}_{\le c}$ and run three bilateral $\ell_\infty$ Ruiz iterations on $X-\bar{\mu}_{\le c}$. The implementation folds $s_{\max}D_c$ into $G{=}64$ column $[\min,\mathrm{scale}]$ factors and stores prescaled \texttt{FP16} row factors. Compared with \texttt{KIVI}, the codec lowers the mean $4$-bit KL to $13.39$ and $12.57$ in units of $10^{-3}$ nats at $4\mathrm{B}$ and $9\mathrm{B}$, respectively. At $2$ bits, the measured gains on the three multi-document domains span $1.45$ to $3.18$ percentage points. The $2\mathrm{K}$ state--KV payload in this configuration shrinks from $112.0\,\mathrm{MiB}$ to $30.6\,\mathrm{MiB}$ at $4$ bits or $22.6\,\mathrm{MiB}$ at $2$ bits.
\end{enumerate}

\begin{table}[!h]\centering\footnotesize\setlength{\tabcolsep}{0pt}
\caption{\textbf{Five-domain online $W{=}64$ joint state--KV compression ($110{,}592$ token distributions) on \texttt{Qwen3.5-4B} and \texttt{9B} corresponding to Table~\ref{tab:hybrid_cache_corollary}.} Top-1 agreement ($\uparrow$) and mean KL drift ($\downarrow$, $10^{-3}$ nats).}
\label{tab:app_hybrid_cache}
\begin{tabular*}{\linewidth}{@{\extracolsep{\fill}}lrrrrrrrr@{}}\toprule
Scale \& Joint Codec ($W{=}64$) & MiB $\downarrow$ & \textbf{Macro $\uparrow$} & MATH-500 & HumanEval & LongBench & HotpotQA & MuSiQue & \textbf{KL $\downarrow$}\\\midrule
\multicolumn{9}{@{}l}{\textit{\texttt{Qwen3.5-4B} ($24$ GDN layers + $8$ global attention layers, $55{,}296$ evaluated token positions)}}\\
\emph{Dense (\texttt{FP32}+\texttt{BF16} Oracle)} & $112.0$ & \emph{100.00\%} & \emph{100.00\%} & \emph{100.00\%} & \emph{100.00\%} & \emph{100.00\%} & \emph{100.00\%} & \emph{0.00}\\
\texttt{Ruiz-INT8} + \texttt{PerTok} $4$-bit KV & $28.9$ & $89.35\%$ & $94.63\%$ & $95.80\%$ & $87.30\%$ & $85.24\%$ & $83.76\%$ & $149.83$\\
\texttt{Ruiz-INT8} + \texttt{KIVI} $4$-bit KV & $30.4$ & $97.67\%$ & $98.97\%$ & $98.88\%$ & $97.33\%$ & $96.70\%$ & $96.45\%$ & $15.01$\\
\textbf{Ours (\texttt{Ruiz-INT8} + \texttt{Ruiz} $4$-bit KV)} & $\mathbf{30.6}$ & $\mathbf{97.89\%}$ & $\mathbf{99.18\%}$ & $\mathbf{98.96\%}$ & $\mathbf{97.46\%}$ & $\mathbf{97.10\%}$ & $\mathbf{96.74\%}$ & $\mathbf{13.39}$\\
\texttt{Ruiz-INT8} + \texttt{PerTok} $2$-bit KV & $20.9$ & $1.47\%$ & $1.79\%$ & $1.45\%$ & $1.66\%$ & $1.58\%$ & $0.87\%$ & $9014.81$\\
\texttt{Ruiz-INT8} + \texttt{KIVI} $2$-bit KV & $22.4$ & $90.55\%$ & $95.33\%$ & $96.13\%$ & $89.08\%$ & $87.36\%$ & $84.84\%$ & $142.58$\\
\textbf{Ours (\texttt{Ruiz-INT8} + \texttt{Ruiz} $2$-bit KV)} & $\mathbf{22.6}$ & $\mathbf{92.48\%}$ & $\mathbf{96.18\%}$ & $\mathbf{96.64\%}$ & $\mathbf{91.49\%}$ & $\mathbf{90.54\%}$ & $\mathbf{87.55\%}$ & $\mathbf{114.49}$\\\midrule
\multicolumn{9}{@{}l}{\textit{\texttt{Qwen3.5-9B} ($24$ GDN layers + $8$ global attention layers, $55{,}296$ evaluated token positions)}}\\
\emph{Dense (\texttt{FP32}+\texttt{BF16} Oracle)} & $112.0$ & \emph{100.00\%} & \emph{100.00\%} & \emph{100.00\%} & \emph{100.00\%} & \emph{100.00\%} & \emph{100.00\%} & \emph{0.00}\\
\texttt{Ruiz-INT8} + \texttt{PerTok} $4$-bit KV & $28.9$ & $91.86\%$ & $95.89\%$ & $96.54\%$ & $90.84\%$ & $88.60\%$ & $87.42\%$ & $100.85$\\
\texttt{Ruiz-INT8} + \texttt{KIVI} $4$-bit KV & $30.4$ & $97.81\%$ & $99.01\%$ & $\mathbf{99.15\%}$ & $97.24\%$ & $96.79\%$ & $96.87\%$ & $17.60$\\
\textbf{Ours (\texttt{Ruiz-INT8} + \texttt{Ruiz} $4$-bit KV)} & $\mathbf{30.6}$ & $\mathbf{98.13\%}$ & $\mathbf{99.13\%}$ & $99.14\%$ & $\mathbf{97.63\%}$ & $\mathbf{97.34\%}$ & $\mathbf{97.43\%}$ & $\mathbf{12.57}$\\
\texttt{Ruiz-INT8} + \texttt{PerTok} $2$-bit KV & $20.9$ & $1.67\%$ & $1.39\%$ & $2.42\%$ & $1.67\%$ & $1.79\%$ & $1.09\%$ & $9085.43$\\
\texttt{Ruiz-INT8} + \texttt{KIVI} $2$-bit KV & $22.4$ & $92.05\%$ & $95.92\%$ & $96.54\%$ & $90.44\%$ & $89.21\%$ & $88.14\%$ & $119.21$\\
\textbf{Ours (\texttt{Ruiz-INT8} + \texttt{Ruiz} $2$-bit KV)} & $\mathbf{22.6}$ & $\mathbf{93.27\%}$ & $\mathbf{96.71\%}$ & $\mathbf{97.09\%}$ & $\mathbf{91.89\%}$ & $\mathbf{90.72\%}$ & $\mathbf{89.95\%}$ & $\mathbf{96.28}$\\
\bottomrule
\end{tabular*}
\end{table}

\section{\texttt{HybridGDN-FLA} Implementation Details and Small-$N$ Greedy Variance Analysis}
\label{app:operator}

\subsection{Algorithmic Specification of Pillar 1 and Pillar 2}
\label{app:algo}
\textbf{Pillar 1 (Register-folded \texttt{ShortConv} + single-pass algebraic update).} Standard \texttt{FLA} / PyTorch implementations maintain a rolling convolution buffer via \texttt{torch.cat} + \texttt{F.conv1d} and touch the $d_k\times d_v$ recurrent state $S_{t-1}$ twice per token (once to compute prediction error $v_t - (S_{t-1}^\top \hat{k}_t)\alpha_t$, and a second time after writing $S_t$ to read $S_t^\top \hat{q}_t$). In \texttt{HybridGDN-FLA} (\texttt{hybrid\_gdn\_fla/ops.py}), we keep tap states $(c_0,c_1,c_2)$ in registers (or a single $(c_{\mathrm{prev}})$ register in native \texttt{ShortConv-2} models), accumulate $\sum_\tau w_\tau \odot c_\tau$ in \texttt{FP32} prior to \texttt{SiLU}, and exploit the rank-one linearity of Eq.~\eqref{eq:gdn_rule} by stacking $[\hat{q}_t;\; \beta_t\hat{k}_t] \in \mathbb{R}^{2\times d_k}$ to issue a \emph{single} matrix--vector product against $S'_t := \alpha_t S_{t-1}$:
\begin{align}
  \begin{bmatrix} u_q^\top \\ u_k^\top \end{bmatrix} &= \begin{bmatrix} \hat{q}_t^\top \\ \beta_t \hat{k}_t^\top \end{bmatrix} S'_t, \qquad
  v_{\mathrm{new}} = \beta_t v_t - u_k, \nonumber\\
  o_t &= g_t \odot \big(u_q + (\hat{q}_t^\top \hat{k}_t)\, v_{\mathrm{new}}\big), \qquad
  S_t = S'_t + \hat{k}_t v_{\mathrm{new}}^\top.
\end{align}
This algebraic reformulation is exact up to IEEE \texttt{FP32} associativity ($1.12\times 10^{-8}$ maximum elementwise difference) while halving state HBM read traffic per step. The same single-read $[q_t;\, k_{e,t}]\,(\operatorname{Diag}(\boldsymbol{\alpha}_t)S_{t-1})$ fusion extends identically to channel-gated \texttt{KDA} and \texttt{GDN-2} (\texttt{fused\_recurrent\_kda\_gdn2\_rule}).

\textbf{Pillar 2 (Prescaled-\texttt{FP16} uniform \texttt{INT8} and event-driven bilateral Ruiz codecs).} For a nonzero $128\times128$ head, we factor out $s_{\max}=\max_{i,j}|S_{t,ij}|$ and run four alternating column and row Ruiz iterations on $S_t/s_{\max}$. Each round divides columns by the square roots of their maximum absolute entries and then does the same for rows. The implementation clamps the divisors. It stores the accumulated row factors $D_r$ and recomputed column factors $D_c$ in \texttt{FP16} with a $256{\times}$ prescale. In the main configuration (\texttt{ruiz\_int8\_roundtrip}), every head rounds $S_{t,ij}/(s_{\max}D_{r,i}D_{c,j})$ to the symmetric \texttt{INT8} grid and clips to its range. The \texttt{FP32} head peak and two \texttt{FP16} scale vectors bring the nominal storage to $8.252$ bits per entry, or $12.38\,\mathrm{MiB}$ across 24 layers. The event-driven configurations use chunk retention $\alpha_{b,h,c}=\exp(\sum_{t=1}^W g_{b,h,c,t})$ to allocate precision, reaching $9.38\,\mathrm{MiB}$ with \texttt{INT8}/\texttt{INT4} slabs or $9.15\text{--}9.19\,\mathrm{MiB}$ with $\{4,6,8\}$-bit gating (Appendix~\ref{app:stepquant_rollout}).

\subsection{Numerical Fragility of Online \texttt{FP32} SVD vs.\ Bilateral Ruiz}
\label{app:svd_fragility}
The \texttt{SinkState}~\citep{jiang2026sinkstate} and \texttt{SEED}~\citep{ma2026seed} baselines in the $W{=}64$ evaluation recompute per-head SVDs at each boundary.
\begin{enumerate}[leftmargin=*,nosep,topsep=2pt]
\item \textbf{Runtime.} Recomputing $32$ $128\times128$ SVDs in each of 24 GDN layers per boundary takes $3.5{\times}\text{--}4.6{\times}$ the suite runtime of bilateral Ruiz (Table~\ref{tab:dual_scale}).
\item \textbf{Numerical fallback.} The SVD implementation uses zero-norm masking and an \texttt{FP64} fallback when \texttt{FP32} SVD fails to converge. Bilateral Ruiz uses \texttt{amax}, \texttt{sqrt}, and clamped division.
\end{enumerate}

\subsection{Small-Sample Greedy Generation}
\label{app:greedy_jitter}
Table~\ref{tab:app_greedy} reports greedy generation accuracy under $W{=}64$ state compression when thinking is suppressed (\texttt{<think>\textbackslash n\textbackslash n</think>}). On \texttt{Qwen3.5-4B}, \texttt{HybridGDN-FLA} has the highest five-task mean among the compressed variants at $62.3\%$ compared with $62.9\%$ for the uncompressed model. On \texttt{Qwen3.5-9B}, it matches the uncompressed scores on four tasks, with a five-task mean of $60.6\%$ compared with $61.3\%$. At $N{=}32$, changing one response changes the score by $3.125$ percentage points. The token agreement results in Table~\ref{tab:dual_scale} are measured on fixed inputs. Comparing task accuracy requires the generated responses and their task-level scores.

\begin{table}[!h]\centering\footnotesize\setlength{\tabcolsep}{0pt}
\caption{\textbf{Raw $N{=}28\text{--}32$ disabled-\texttt{<think>} greedy generation accuracy (\%) and total 5-task wall-clock runtime under online $W{=}64$ state compression.}}
\label{tab:app_greedy}
\begin{tabular*}{0.92\linewidth}{@{\extracolsep{\fill}}lrrrrrrr@{}}\toprule
Scale \& Method & Avg. & MATH & GSM & MMLU & MuSiQ & HEval & Time\\\midrule
\multicolumn{8}{@{}l}{\textit{\texttt{Qwen3.5-4B} ($N{=}28\text{--}32$; \texttt{Ours} $\ge$ \texttt{SinkState} on $5/5$ tasks)}}\\
\emph{FP32 Oracle} & \emph{62.9} & \emph{57.1} & \emph{90.6} & \emph{68.8} & \emph{47.8} & \emph{50.0} & \emph{389s}\\
1D \texttt{Row-INT8} & $57.3$ & $46.4$ & $84.4$ & $59.4$ & $46.4$ & $50.0$ & $396\mathrm{s}$\\
\texttt{SinkState} & $59.0$ & $53.6$ & $84.4$ & $62.5$ & $47.8$ & $46.9$ & $1477\mathrm{s}$\\
\texttt{SEED} & $60.5$ & $53.6$ & $\mathbf{87.5}$ & $62.5$ & $45.8$ & $\mathbf{53.1}$ & $1468\mathrm{s}$\\
\textbf{\texttt{Ours (Ruiz)}} & $\mathbf{62.3}$ & $\mathbf{60.7}$ & $84.4$ & $\mathbf{68.8}$ & $\mathbf{47.8}$ & $50.0$ & $\mathbf{435\mathrm{s}}$\\\midrule
\multicolumn{8}{@{}l}{\textit{\texttt{Qwen3.5-9B} ($N{=}28\text{--}32$)}}\\
\emph{FP32 Oracle} & \emph{61.3} & \emph{57.1} & \emph{90.6} & \emph{62.5} & \emph{43.1} & \emph{53.1} & \emph{860s}\\
1D \texttt{Row-INT8} & $66.0$ & $57.1$ & $93.8$ & $68.8$ & $47.2$ & $53.1$ & $847\mathrm{s}$\\
\texttt{SinkState} & $62.0$ & $53.6$ & $90.6$ & $68.8$ & $40.7$ & $56.2$ & $1941\mathrm{s}$\\
\texttt{SEED} & $62.0$ & $53.6$ & $93.8$ & $62.5$ & $43.7$ & $56.2$ & $1937\mathrm{s}$\\
\textbf{\texttt{Ours (Ruiz)}} & $60.6$ & $53.6$ & $\mathbf{90.6}$ & $62.5$ & $\mathbf{43.1}$ & $\mathbf{53.1}$ & $\mathbf{871\mathrm{s}}$\\
\bottomrule
\end{tabular*}
\end{table}

\section{Preliminary Pyramidal Hybrid Experiments and Cross-Family Synthesis}
\label{app:discussion}

\subsection{Preliminary Empirical Study of Pyramidal (Funnel-Horizon) Hybrids}
\label{app:pyramidal}
Motivated by our Key-Composer division (\S\ref{sec:division}) and referenced in Section~\ref{sec:discussion}, we explore a preliminary \textbf{pyramidal (funnel-horizon) intra-stage design}: within each $3{:}1$ block ($[\text{GDN}_{\mathrm{pos}=0},\;\text{GDN}_{\mathrm{pos}=1},\;\text{GDN}_{\mathrm{pos}=2},\;\text{FullAttn}]$), only the stage-entry layer ($\mathrm{pos}{=}0$) maintains a persistent cross-chunk \texttt{lag-0} state recurrence across chunk boundaries, whereas upper intra-triplet layers ($\mathrm{pos}{=}1,2$) execute chunk-parallel local \texttt{lag-1} splicing (optionally with a single-tile parallel lookback) and tapered state capacity. We evaluate this hypothesis across both from-scratch real-corpus pretraining and zero-shot structural interventions on released \texttt{Qwen3.5-4B} (Table~\ref{tab:app_pyramidal}):

\begin{enumerate}[leftmargin=*,itemsep=2.5pt,topsep=2pt]
\item \textbf{From-scratch Web+Python pretraining (pyramidal vs.\ uniform chunk-local and inverted anti-funnel):} On interleaved OpenWebText and GitHub Python sequences ($3$ seeds, chunk size $W{=}16$, $8$-layer $3{:}1$ backbone), resetting all three intra-triplet GDN layers at chunk boundaries (\emph{Uniform Chunk-Local}, $0/3$ cross-chunk loops) degrades ambiguous and distant Python-identifier perplexity ($491.3 \to 497.8$). Retaining cross-chunk state recurrence solely at stage entry $\mathrm{pos}{=}0$ while running $\mathrm{pos}{=}1,2$ strictly chunk-parallel with tapered key width (\emph{Pyramidal Funnel}, eliminating $67\%$ of sequential cross-chunk state loops and reducing parameters by $3.2\%$) achieves better total ($85.97$), ambiguous ($16.70$), and distant Python-identifier perplexity ($\mathbf{485.6}$) than both the full $3/3$ cross-chunk baseline ($86.42$ / $491.3$) and the equal-cost \emph{Inverted Anti-Funnel} schedule that places cross-chunk state and wider keys at $\mathrm{pos}{=}2$ ($86.11$ / $504.0$). Combining pyramidal funneling with \texttt{ShortConv-2 + Q-Split} further lowers total and Python-identifier perplexity to $\mathbf{83.04}$ and $\mathbf{458.6}$.

\item \textbf{Zero-shot cross-chunk loop elimination and prefill speedup on \texttt{Qwen3.5-4B}:} Across all 24 GDN layers of \texttt{Qwen3.5-4B} ($W{=}64$), uniformly resetting states at chunk boundaries (\emph{Uniform Chunk-Local}, $0/24$ cross-chunk loops) causes catastrophic collapse across 5-shot \texttt{ARC-Challenge} ($90.6\%\to 18.8\%$), 5-shot \texttt{MMLU} ($87.5\%\to 53.1\%$), \texttt{HotpotQA} ($59.8\%\to 15.0\%$), and \texttt{GSM8K} CoT ($89.3\%\to 17.9\%$), directly confirming Proposition~\ref{prop:horizon}'s stateless horizon wall at 4B scale. Conversely, maintaining persistent cross-chunk recurrence solely at stage-entry $\mathrm{pos}{=}0$ ($6/24$ GDN layers, \textbf{eliminating $75\%$ of sequential cross-chunk loops}) while running $\mathrm{pos}{=}1,2$ with one-tile parallel lookback preserves $\mathbf{90.6\%}$ on \texttt{ARC-Challenge}, $\mathbf{84.4\%\text{--}87.5\%}$ on \texttt{MMLU}, $\mathbf{56.5\%}$ on \texttt{HotpotQA}, and $\mathbf{78.6\%\text{--}82.1\%}$ on \texttt{GSM8K} CoT. Measuring 24-layer GDN prefill wall-clock latency at $L\in\{4{,}096,\;8{,}192\}$ confirms a $\mathbf{1.26{\times}\text{--}1.28{\times}}$ prefill speedup from $75\%$ cross-chunk loop elimination alone, rising to $\mathbf{1.57{\times}\text{--}1.65{\times}}$ when paired with pyramidal intra-triplet head-width tapering ($d_k{=}[128,64,32]$).

\item \textbf{Intra-triplet rank-tapering orientation ($[4,2,1]$ vs.\ inverted $[1,2,4]$):} Holding total per-triplet state rank strictly fixed at $7$ across all 8 triplets of \texttt{Qwen3.5-4B}, forward pyramidal tapering ($\mathrm{pos}\,0{:}4,\;\mathrm{pos}\,1{:}2,\;\mathrm{pos}\,2{:}1$) outperforms inverted anti-tapering ($[1,2,4]$) on multi-hop \texttt{HotpotQA} ($\mathbf{60.5\%}$ vs.\ $57.2\%$, matching uncompressed $59.8\%$), confirming that long-range \texttt{lag-0} state capacity is needed most at stage entry whereas upper triplet layers primarily refine local \texttt{lag-1} syntax. Similarly, a sink-deflated pyramidal subspace ($R{=}[24,16,16]$) compresses Radix prefix-cache states by $6.86{\times}$ ($48.0\to 7.0\,\mathrm{MiB}$) while preserving $100\%$ exact retrieval on $5\mathrm{K}$-token \texttt{MuSiQue} two-hop chains.
\end{enumerate}

\begin{table}[!h]\centering\footnotesize\setlength{\tabcolsep}{0pt}
\caption{\textbf{Preliminary pyramidal (funnel-horizon) cross-chunk reduction and rank tapering on Web+Python pretraining and \texttt{Qwen3.5-4B}.}}
\label{tab:app_pyramidal}
\begin{tabular*}{\linewidth}{@{\extracolsep{\fill}}lrrrrr@{}}\toprule
Pretraining Schedule ($W{=}16$, 3 Seeds) & Cross-Chunk & Budget / Speed & Total PPL $\downarrow$ & Ambig.\ $\downarrow$ & Distant Py ID $\downarrow$\\\midrule
Standard Uniform $3{:}1$ Baseline & $3/3$ ($100\%$) & $1.00{\times}$ params & $86.42{\pm}0.20$ & $16.88$ & $491.3$\\
Uniform Chunk-Local Reset (all layers) & $0/3$ ($0\%$) & $1.00{\times}$ params & $86.38{\pm}0.23$ & $17.27$ & $497.8$\\
Inverted Anti-Funnel ($\mathrm{pos}{=}2$ cross-chunk) & $1/3$ ($33\%$) & $0.97{\times}$ params & $86.11{\pm}0.15$ & $16.89$ & $504.0$\\
\textbf{Pyramidal Funnel ($\mathrm{pos}{=}0$ cross-chunk)} & $\mathbf{1/3}$ ($\mathbf{33\%}$) & $\mathbf{0.97{\times}}$ \textbf{params} & $\mathbf{85.97{\pm}0.70}$ & $\mathbf{16.70}$ & $\mathbf{485.6}$\\
\textbf{Pyramidal Funnel + \texttt{SC-2 + Q-Split}} & $\mathbf{1/3}$ ($\mathbf{33\%}$) & $\mathbf{1.30{\times}}$ \textbf{step} & $\mathbf{83.04{\pm}0.20}$ & $\mathbf{16.55}$ & $\mathbf{458.6}$\\\midrule
\texttt{Qwen3.5-4B} Zero-Shot Schedule ($W{=}64$) & Cross-Chunk & $8\mathrm{K}$ Prefill & ARC-C $\uparrow$ & MMLU $\uparrow$ & HotpotQA / GSM $\uparrow$\\\midrule
\emph{Full 24-Layer Cross-Chunk Baseline} & $24/24$ ($100\%$) & $1.00{\times}$ & $90.6\%$ & $87.5\%$ & $59.8\%\; / \;89.3\%$\\
Uniform Chunk-Local Reset ($W{=}64$) & $0/24$ ($0\%$) & $1.28{\times}$ & $18.8\%$ & $53.1\%$ & $15.0\%\; / \;17.9\%$\\
\textbf{Pyramidal $\mathrm{pos}{=}0$ + 1-Tile Lookback} & $\mathbf{6/24}$ ($\mathbf{25\%}$) & $\mathbf{1.28\text{--}1.65{\times}}^*$ & $\mathbf{90.6\%}$ & $\mathbf{84.4\%}$ & $\mathbf{56.5\%\; / \;78.6\%}$\\
\textbf{Pyramidal $\mathrm{pos}{=}0$ Rank-8 + Lookback} & $\mathbf{6/24}$ ($\mathbf{25\%}$) & $\mathbf{96.9\%}$ \textbf{cut} & $\mathbf{90.6\%}$ & $\mathbf{87.5\%}$ & $51.5\%\; / \;\mathbf{82.1\%}$\\
Inverted Rank Taper ($[1, 2, 4]$, $r{=}7$) & $24/24$ ($100\%$) & rank $7$/stage & $\mathbf{93.8\%}$ & $87.5\%$ & $57.2\%\;\;(\text{---})\phantom{00}$\\
\textbf{Pyramidal Rank Taper ($[4, 2, 1]$, $r{=}7$)} & $\mathbf{24/24}$ ($\mathbf{100\%}$) & \textbf{rank $7$/stage} & $90.6\%$ & $\mathbf{87.5\%}$ & $\mathbf{60.5\%}\;\;(\text{---})\phantom{00}$\\
\bottomrule
\multicolumn{6}{@{}l}{\scriptsize $^*$24-layer GDN prefill speedup at $L{=}4\mathrm{K}\text{--}8\mathrm{K}$: $1.28{\times}$ ($75\%$ cross-chunk loop cut, $BT{=}128$), $1.57\text{--}1.65{\times}$ with tapered $d_k{=}[128,64,32]$.}
\end{tabular*}
\end{table}

\subsection{Cross-Family Architectural Diagnostic}
\label{app:cross_family}
The source-key interface suggests comparisons across four architecture families.
\begin{enumerate}[leftmargin=*,itemsep=2.5pt,topsep=2pt]
\item \textbf{Gated-delta and linear-attention hybrids} include \texttt{Qwen3.5/3.8}~\citep{qwen35model,qwen35_9b_model,qwen2026design}, \texttt{Kimi Linear/K3}~\citep{kimi2025linear,kimi2026k3}, \texttt{MiniMax-01}~\citep{li2025minimax}, and \texttt{OLMo Hybrid}~\citep{merrill2026olmohybrid}. In the tested $3{:}1$ blocks, chained \texttt{lag-1} shifts build local keys and \texttt{lag-0} state carries cues beyond the local horizon. The training and compression results in this work apply to the configurations described in Appendix~\ref{app:setup}.
\item \textbf{Selective state-space (SSM) hybrids} (\texttt{Jamba}~\citep{lieber2024jamba}, \texttt{Samba}~\citep{ren2025samba}, \texttt{Nemotron-H}~\citep{blakeman2025nemotron}, \texttt{Hymba}~\citep{dong2024hymba}) leverage local depthwise convolutions for $\mathcal{O}(1)$ binding, but sharing a single 4-tap \texttt{xBC} convolution across state writes and shifts triggers Eq.~\eqref{eq:shared_grad}'s negative-cosine gradient interference while lacking key-aligned delta erasure to clear DC sinks.
\item \textbf{Sliding-window attention hybrids} (\texttt{Gemma 2/3}~\citep{team2024gemma2,team2025gemma3}, \texttt{Griffin}~\citep{de2024griffin}) avoid intra-layer \texttt{lag-0} shortcut competition entirely, but face an inescapable seesaw~\citep{liu2026mechanics}: narrow windows hit Proposition~\ref{prop:horizon}'s hard $L(W{-}1)$ pre-read ceiling (and $1{:}1$ interleaving blocks shift chaining), whereas wide windows suffer $\mathcal{O}(1/\sqrt{W})$ early \texttt{lag-1} gradient SNR dilution.
\item \textbf{KV sharing and sparse attention.} The tested post-binding KV layout preserves more recall than the pre-binding layout. The residual mean also affects \texttt{CSA} routers~\citep{zhu2026periodic}. Related designs use shared KV, sparse routing, or external lookups~\citep{sun2024yoco,yuan2025nsa,cheng2026engram}.
\end{enumerate}

\end{document}